\documentclass[runningheads]{llncs}
\usepackage{booktabs} % For pretty tables
\usepackage{subcaption} % For sub-figures
\usepackage{graphicx}
\usepackage{amsfonts}
\usepackage{xcolor}
\usepackage[left]{lineno} % 'left' aligns numbers on the left
\usepackage{amsmath}
\usepackage{amssymb}
\usepackage{lipsum}
\usepackage{array}
\usepackage{longtable}

\usepackage{tikz}
\usetikzlibrary{shapes.geometric,arrows.meta,calc,fit,decorations.pathreplacing,calc}

\newcommand{\vect}[1]{\mathbf{#1}}

\begin{document}

\title{
% Interpretable Evaluation of Disentanglement through Natural Language Concepts
Concept-based Measures of Disentanglement for Interpretable Data Descriptions
}
\titlerunning{~}

\author{
Andrea Pollastro\inst{1} \and
Andrea Apicella\inst{2} \and
Francesco Isgrò$^{\dag}$\inst{1} \and
Roberto Prevete$^{\dag}$\inst{1}
}
\authorrunning{A. Pollastro, A. Apicella, F. Isgrò, and R. Prevete}

\institute{
Department of Electrical Engineering and Information Technology, University of Naples Federico II, 80125, Naples, Italy
\and
Department of Information Engineering, Electrical Engineering, and Applied Mathematics, University of Salerno, 84084, Fisciano (Salerno), Italy
}
\maketitle

\begingroup
\renewcommand\thefootnote{\dag}
\footnotetext{These authors share senior authorship.}
\endgroup

%
% \linenumbers % Activate line numbering
\begin{abstract}
In a disentangled latent representation, each dimension captures a single factor of variation, yet verifying whether a model has actually learned such a representation remains difficult.
Most existing metrics require every observation to be annotated with the values of its factors, an assumption that holds for synthetic benchmarks but rarely for real-world data.
% We propose a framework that overcomes this limitation by replacing instance-level annotations with a vocabulary of natural language concepts, specified once for the whole dataset.
We propose Concept-based Analysis of Disentanglement for Interpretable Descriptions (CANDID), a framework that overcomes this limitation by replacing instance-level annotations with a vocabulary of natural language concepts, specified once for the whole dataset.
Observations and concepts are mapped into a common space, each observation is characterized by the concepts it expresses, and the dependence between latent dimensions and concepts is measured, so that established disentanglement metrics can be computed at the level of both concepts and factors.
Focusing on the image domain, we show that on \textsc{3DShapes}, \textsc{dSprites}, and \textsc{MPI3D-Real} the resulting scores correlate positively with label-based ones and largely recover the ordering of models by disentanglement quality, without accessing any annotation.
On \textsc{CelebA}, without using its annotations, CANDID yields scores largely consistent with the expected ordering of models and interprets the latent space in terms of natural language concepts, describing both its dimensions and individual observations.
By defining the factors of interest in natural language, CANDID makes disentanglement measurable without annotations and allows the same latent representation to be assessed and interpreted under different vocabularies, according to the characteristics relevant to the application at hand.
\end{abstract}

\section{Introduction}
\label{sec:introduction}

In recent years, machine learning research has increasingly focused on learning low-dimensional \emph{latent representations} that capture the underlying structure of complex data~\cite{bengio2013representation,wang2024disentangled,carbonneau2022measuring}.
Within this field, a prominent and still challenging line of research assumes that such structure can be described by a set of independent \emph{factors of variation}, and seeks representations that reflect them.
Ideally, each latent variable should capture a single factor rather than entangling several of them, so that moving along one latent dimension changes only the corresponding factor.
Such a representation is said to be \emph{disentangled}~\cite{bengio2013representation,wang2024disentangled}.
This property has been associated with several benefits, including a task-agnostic structure, improved performance on downstream tasks, and stronger generalization under covariate shift~\cite{carbonneau2022measuring,locatello2020weakly,locatello2019challenging}.
When the factors are also human-meaningful, the representation can further be considered \emph{interpretable}~\cite{zhu2021and}.

Driven by advances in deep learning, extensive research has explored \emph{deep latent variable models} to learn disentangled latent representations. 
These models build on the classical latent variable model framework~\cite{bishop1998latent}, which assumes that the observed data are generated from a set of latent variables, whose values form the latent representation.
Specifically, they employ deep neural networks to learn a generative mapping from latent variables to data and, in some architectures, an inference mapping from data to latent variables. 
A widely adopted instance is the variational autoencoder (VAE)~\cite{kingma2013auto,pollastro2025sincvae,pollastro2026instance}, in which an encoder approximates the posterior distribution of the latent variables given an observation and a decoder models the generative process.
Starting from the VAE, a wide range of methods has been proposed to promote disentanglement through different mechanisms~\cite{higgins2017betavae,kim2018disentangling,chen2018isolating,kumar2017variational,carbonneau2022measuring}. 
However, even when disentangled, the learned factors do not necessarily align with human-meaningful concepts, so disentanglement alone does not guarantee interpretability~\cite{locatello2019challenging,zhu2021and,do2020theory}.

Evaluating the extent to which a model achieves disentanglement is also challenging, and several metrics have been proposed to address this problem.
Most existing metrics, such as the disentanglement, completeness and informativeness (DCI) score~\cite{eastwood2018framework} and the mutual information gap (MIG)~\cite{chen2018isolating}, require a dataset in which every observation is annotated with the values of a predefined set of factors of variation underlying the data, often as discrete labels.
We refer to these metrics as \emph{label-based}.
Since the annotations are generally defined by human operators, the factors they describe are, by construction, tied to human-meaningful concepts.
Such annotations are readily available for synthetic benchmarks like \textsc{3DShapes}~\cite{kim2018disentangling}, where the generative factors are known by design.
In real-world datasets, in contrast, these factors are typically unknown, and exhaustive instance-level annotation is often impractical.
A distinct family of approaches, which we refer to as \emph{label-free}, removes the need for annotations by relying solely on the statistical structure of the latent space~\cite{do2020theory,duan2020Unsupervised,liu2020measuring}, and can therefore be applied to datasets whose factors of variation are unknown.
This flexibility, however, comes at the cost of interpretability.
Unlike label-based metrics, whose scores inherit the semantics of the annotated factors, label-free scores lack a semantic anchor to human-meaningful concepts.

In this work, we propose Concept-based Analysis of Disentanglement for Interpretable Descriptions (CANDID), a framework that quantifies the disentanglement of a model's latent representations without instance-level annotations, while providing the interpretability that label-free approaches typically lack.
To this end, we assume access only to a dataset and to a \emph{concept vocabulary}, namely a set of natural language \emph{concepts} describing characteristics expected to be present in the data.
Unlike instance-level annotations, this vocabulary is specified once for the whole dataset. It can also be tailored to the application at hand, so that the same dataset can be assessed under different vocabularies.
Each concept denotes a specific value of a factor of variation (e.g., \emph{cube} or \emph{sphere}). Optionally, concepts expressing values of the same factor can be grouped to define that factor (e.g., \emph{object shape}), just as an annotated factor is defined by the set of values it can take.
This allows the assessment to be carried out both at the level of individual concepts and at the level of factors.
We then measure how strongly each concept is encoded along each latent dimension and, when factors are defined, aggregate these measurements over the concepts of each factor.
Finally, we assess whether distinct concepts, or distinct factors, are encoded along distinct latent dimensions.
The same vocabulary also enables instance-level interpretability, as each observation can be described by the concept its latent representation expresses for each factor. 

CANDID comprises four components:
(i) a mechanism to relate natural language concepts to input observations; 
(ii) a mechanism that, given a concept vocabulary, determines which concepts each observation exhibits and to what extent, yielding an instance-level characterization; 
(iii) a measure that, based on these characterizations, quantifies the statistical dependence between each concept and each latent dimension, and thus how well the model disentangles the concepts, or factors, in the vocabulary; and
(iv) when factors are defined, a mechanism that describes an individual observation through the concept its latent representation expresses for each factor.
By design, the framework is domain-agnostic: its components are defined by the functionalities they must provide, and can be instantiated with different domain-specific implementations.
Since methods providing these functionalities are especially mature for image data, we focus on this domain.
For (i), we use vision-language models such as contrastive language-image pre-training (CLIP)~\cite{radford2021learning}, which embed images and arbitrary natural language concepts in a shared space where their semantic proximity can be assessed.
For (ii), we use sparse linear concept embeddings (SpLiCE)~\cite{bhalla2024interpreting}, which builds on CLIP to approximate each image embedding as a sparse, non-negative combination of text embeddings of concepts from the vocabulary, with coefficients quantifying the contribution of each concept to the image.
For (iii), these coefficients serve as instance-level characterizations, and the dependence between each concept and each latent dimension can be measured with any suitable statistical dependence measure, including established disentanglement metrics such as DCI and MIG.
For (iv), each concept is associated with a latent prototype, defined as the average latent representation of the observations expressing it, and each factor of an observation is assigned the concept whose prototype is closest to its latent representation.

We validate CANDID on VAEs, given their widespread use in disentanglement research, although it is in principle applicable to any deep latent variable model.
Experiments are conducted on three labeled benchmark datasets, \textsc{3DShapes}~\cite{kim2018disentangling}, \textsc{dSprites}~\cite{higgins2017betavae}, and \textsc{MPI3D-Real}~\cite{gondal2019transfer}, where the ranking of models by disentanglement quality obtained with label-based metrics, namely DCI and MIG, serves as a reference.
We further show the applicability of the framework in a fully label-free setting on the \textsc{CelebA}~\cite{liu2015faceattributes} dataset, where the instance-level attribute annotations are disregarded. In this setting, we use the estimated dependencies between concepts and latent dimensions to interpret the learned latent space and to describe individual observations through concepts.

The results show that CANDID yields scores positively correlated with those of label-based metrics on all benchmarks, largely recovering the reference ranking of models.
On \textsc{CelebA}, the framework further provides an interpretable, concept-based characterization of both the latent space and individual observations.
Our contributions can be summarized as follows:
\begin{itemize}
    \item \textbf{Disentanglement evaluation without instance-level annotations.} We propose CANDID, a framework to evaluate how well a model disentangles its latent representations using a dataset-level natural language concept vocabulary.
    \item \textbf{Benchmark validation.} We show on \textsc{3DShapes}, \textsc{dSprites}, and \textsc{MPI3D-Real} that the framework yields scores positively correlated with those of label-based metrics, largely recovering the expected ordering of models.
    \item \textbf{Fully label-free interpretation.} On \textsc{CelebA}, without using its attribute annotations, we show that the estimated dependencies between concepts and latent dimensions yield a concept-based interpretation of the learned latent space.
    \item \textbf{Instance-level description.} On \textsc{CelebA}, we further show that the framework can describe an individual observation through the concept its latent representation expresses for each factor.
\end{itemize}
The remainder of this work is organized as follows. 
Section~\ref{sec:related_works} reviews label-based and label-free disentanglement metrics. 
Section~\ref{sec:proposed_method} introduces CANDID, and Section~\ref{sec:experimental_setup} describes its implementation and the experimental setup.
Section~\ref{sec:results} reports the experimental results.
Section~\ref{sec:discussion} discusses the properties and limitations of the framework, and Section~\ref{sec:conclusions} concludes and outlines future directions.

\section{Related Works}
\label{sec:related_works}
In this section, we review commonly adopted label-based metrics for evaluating the disentanglement of latent representations, followed by the label-free alternatives proposed in the literature.
For each family, we highlight how our framework differs.

A variety of metrics have been proposed to quantify disentanglement using instance-level factor annotations.
Higgins et al.~\cite{higgins2017betavae} proposed the $\beta$-VAE score, which trains a linear classifier to predict which factor is held fixed across pairs of samples, using the average absolute difference of their latent representations as input.
The FactorVAE score~\cite{kim2018disentangling} replaces pairs with batches of samples sharing the same value of the fixed factor, normalizes each latent dimension by its empirical standard deviation over the dataset, and maps the dimension with the lowest within-batch variance to the fixed factor through a majority-vote classifier.
The mutual information gap (MIG)~\cite{chen2018isolating} estimates, from the annotated dataset, the mutual information (MI)~\cite{hastie2009elements} between each latent dimension and each factor of variation. For each factor, it then computes the gap between the two highest values across latent dimensions, normalized by the factor's entropy, and averages these gaps over all factors. A high score indicates that each factor is captured predominantly by a single latent dimension.
The separated attribute predictability (SAP) score~\cite{kumar2017variational} follows the same gap-based logic as MIG, but replaces MI with the predictability of each factor from each individual latent dimension, averaging over factors the difference between the two most predictive dimensions.
The disentanglement, completeness and informativeness (DCI) framework~\cite{eastwood2018framework} trains a regressor for each factor of variation to derive an importance matrix, which quantifies the relevance of each latent dimension in predicting each factor. From this matrix, disentanglement measures the extent to which each latent dimension captures a single factor, and completeness the extent to which each factor is captured by a single latent dimension, while informativeness is measured through the prediction error of the regressors.
A comprehensive comparison and critical analysis of these metrics is provided in~\cite{locatello2019challenging,carbonneau2022measuring}.
Despite their diversity, all these label-based metrics share a fundamental limitation, as they require instance-level annotations of the factors of variation, which restricts their applicability to datasets where such annotations are available, typically synthetic benchmarks.
In contrast, CANDID relies only on a concept vocabulary specified once at the dataset level, without requiring any instance-level annotation.

A limited number of label-free alternatives have been proposed.
Duan et al.~\cite{duan2020Unsupervised} introduced the unsupervised disentanglement ranking (UDR), which scores each model through pairwise comparisons of its latent representation with those of models trained with the same hyperparameters but different random seeds, under the assumption that disentangled representations are more consistent across runs than entangled ones.
Liu et al.~\cite{liu2020measuring} proposed two label-free metrics for content-style disentanglement, namely distance correlation, which measures the dependence between the content and style components, and information-over-bias, which quantifies the information each component encodes about the input relative to a decoder that only has access to a learned bias. Both operate at the level of the two components rather than of individual latent dimensions.
Do and Tran~\cite{do2020theory} formalized disentanglement through three information-theoretic properties, namely informativeness, separability, and interpretability, and proposed corresponding metrics. The first two are label-free but not grounded in human-meaningful concepts, whereas the third is grounded in such concepts but requires instance-level factor annotations.
Overall, none of these label-free metrics provides an interpretable evaluation.
CANDID addresses this gap by grounding the evaluation in a dataset-level concept vocabulary, thus yielding an interpretable characterization of the latent dimensions while requiring no instance-level annotations.
Beyond evaluation, it also describes each observation through the concepts its latent representation expresses, thereby revealing what the model has captured about it.
We do not compare our approach against these label-free metrics, as they pursue a different objective.
Since they rely solely on intrinsic properties of the representation, a model may score well on them without encoding any human-meaningful factor~\cite{locatello2019challenging,zhu2021and,do2020theory}, which would make a direct comparison uninformative.
\section{Proposed Framework}
\label{sec:proposed_method}
In this section, we describe CANDID and the components it relies on, whose instantiation is presented in Section~\ref{sec:experimental_setup}.

CANDID requires only the dataset $\mathcal{D} = \{\vect{x}^{(i)}\}_{i=1}^{N}$ of $N$ observations $\vect{x}^{(i)} \in \mathbb{R}^{d_x}$, the latent representations $\vect{z}^{(i)} \in \mathbb{R}^{d_z}$ inferred by the model, and a concept vocabulary $\mathcal{V} = \{v_1, \dots, v_t\}$ of $t$ concepts, specified once at the dataset level and describing characteristics expected to be present in the data.
The framework comprises four components, namely 
(i) a mechanism relating natural language concepts to input observations;
(ii) a criterion to determine which concepts are expressed in each observation, and to what extent;
(iii) a measure of the statistical dependence between each concept and each latent dimension across the dataset, from which disentanglement is assessed; and
(iv) when factors are defined, a mechanism describing an individual observation through the concept its latent representation expresses for each factor.

\begin{figure}[t!]
    \centering
    \scalebox{0.9}{
        \begin{tikzpicture}[
    >=Stealth,
    font=\scriptsize,
    % inputs
    block/.style={draw, fill=white, thick, align=center, minimum height=1.0cm, inner sep=4pt},
    % functions of the framework (psi, Phi, delta, alpha)
    fn/.style={draw, fill=black!6, thick, rounded corners=2pt, align=center,
               minimum width=0.7cm, minimum height=0.6cm, inner sep=2pt},
    % component badges
    badge/.style={circle, fill=black!70, text=white, font=\tiny, inner sep=0pt, minimum size=0.3cm},
    lab/.style={align=center},
    dim/.style={text=black!55},
    note/.style={font=\scriptsize\itshape, text=black!55, align=center},
    cell/.style={draw=black!40, line width=0.3pt},
    mat/.style={draw, thick},
    hl/.style={draw=line-orange, very thick},
    brace/.style={decorate, decoration={brace, amplitude=3pt}, thick},
]
    \definecolor{model-blue}{RGB}{219, 230, 245}
    \definecolor{line-orange}{RGB}{235, 120, 36}
    \definecolor{data-blue}{RGB}{70, 130, 180}
    \definecolor{g1}{RGB}{40, 140, 100}
    \definecolor{g2}{RGB}{120, 80, 170}
    \definecolor{g3}{RGB}{180, 60, 110}

    % ================= inputs =================
    \node[block, minimum width=1.9cm] (data) at (-0.25, 0.3) {Dataset\\$\mathcal{D} = \{\vect{x}^{(i)}\}_{i=1}^{N}$};
    \node[block, minimum width=1.9cm] (vocab) at (-0.25, -3.35) {Concept\\vocabulary\\$\mathcal{V}=\{v_1, \dots, v_t\}$};

    % ================= model under evaluation =================
    \draw[thick, fill=model-blue] (1.8, 0.9) -- (3.7, 1.2) -- (3.7, 2.2) -- (1.8, 2.5) -- cycle;
    \node[lab] at (2.7, 1.7) {Model under\\evaluation};
    \coordinate (model-w) at (1.8, 1.7);
    \coordinate (model-e) at (3.7, 1.7);

    % ================= (i) common space =================
    \draw[dashed, black!50, rounded corners=3pt] (1.45, -3.80) rectangle (2.45, -0.80);
    \node[badge] at (2.45, -0.80) {i};
    \node[fn] (psix) at (1.95, -1.25) {$\psi_x$};
    \node[fn] (psiv) at (1.95, -3.35) {$\psi_v$};
    % small depiction of the common space E: observations (dots) and concepts (triangles)
    \node[draw=black!60, fill=black!3, rounded corners=2pt, minimum size=0.8cm, inner sep=0pt] (E) at (1.95, -2.30) {};
    \node[anchor=north west, inner sep=1.5pt] at (E.north west) {$\mathcal{E}$};
    \foreach \dx/\dy in {0.08/0.22, 0.24/0.06, -0.06/-0.10, 0.14/-0.24, -0.24/-0.22}
        \fill[data-blue] ([shift={(\dx,\dy)}]E.center) circle (0.045);
    \foreach \dx/\dy in {0.26/0.26, -0.12/0.06, 0.02/-0.26}
        \fill[black!65] ([shift={(\dx,\dy+0.05)}]E.center) -- ++(-0.05,-0.085) -- ++(0.1,0) -- cycle;

    % ================= (ii) concept characterization function =================
    \begin{scope}[xshift=0.2cm]
        \node[fn] (phi) at (3.40, -2.30) {$\Phi$};
        \node[badge] at (phi.north east) {ii};
        \node[lab, anchor=north] at (3.40, -2.72) {Concept\\characterization\\function};
    \end{scope}

    % ================= wiring of inputs =================
    \coordinate (split) at (1.3, 0.3);
    \draw[thick] (data.east) -- (split);
    \draw[->, thick] (split) |- (model-w);
    \draw[->, thick] (split) |- (psix.west);
    \draw[->, thick] (vocab.east) -- (psiv.west);
    \draw[->, thick] (psix.south) -- (E.north);
    \draw[->, thick] (psiv.north) -- (E.south);
    \draw[->, thick] (E.east) -- (phi.west);

    % ================= latent representations (N x d_z) =================
    \def\cz{0.28}
    \begin{scope}[xshift=0.4cm]
        \foreach \rowlist [count=\ri from 0] in {
            {25,70,40,85,20},{55,30,80,45,65},{85,50,20,60,35},
            {30,75,55,25,80},{65,25,45,85,30},{45,60,85,35,55}}{
            \foreach \val [count=\ci from 0] in \rowlist {
                \filldraw[fill=data-blue!\val, cell] ({5.0+\ci*\cz}, {2.54-(\ri+1)*\cz}) rectangle ++(\cz, \cz);
            }
        }
        \draw[mat] (5.0, 0.86) rectangle (6.4, 2.54);
        \draw[hl] (5.28, 0.86) rectangle (5.56, 2.54);
        \node[lab, anchor=south] at (5.7, 2.60) {Latent representations\\{\color{black!55}$N \times d_z$}};
        \node[text=line-orange] (zj) at (5.42, 0.62) {$\hat{\vect{z}}_j$};
        \draw[->, thick] (model-e) -- (5.0, 1.7);
        \node[left, inner sep=1pt] at (5.0, 2.40) {$\vect{z}^{(1)}$};
        \node[left, inner sep=1pt] at (5.0, 1.00) {$\vect{z}^{(N)}$};
    \end{scope}

    % ================= concept characterizations (N x t) =================
    \begin{scope}[xshift=0.4cm]
        \foreach \rowlist [count=\ri from 0] in {
            {60,0,0,0,45,0},{0,55,0,70,0,40},{0,0,65,0,50,0},
            {50,0,0,65,0,0},{0,70,0,0,55,35},{0,0,45,80,0,0}}{
            \foreach \val [count=\ci from 0] in \rowlist {
                \filldraw[fill=data-blue!\val, cell] ({4.9+\ci*\cz}, {-1.46-(\ri+1)*\cz}) rectangle ++(\cz, \cz);
            }
        }
        \draw[mat] (4.9, -3.14) rectangle (6.58, -1.46);
        \draw[hl] (5.74, -3.14) rectangle (6.02, -1.46);
        \node[lab, anchor=north] at (5.74, -3.20) {Concept\\characterizations\\{\color{black!55}$N \times t$}};
        \node[text=line-orange] (ck) at (5.88, -1.22) {$\hat{\vect{c}}_k$};
        \draw[->, thick] (phi.east) -- (4.9, -2.3);
        \node[left, inner sep=1pt] at (4.9, -1.60) {$\vect{c}^{(1)}$};
        \node[left, inner sep=1pt] at (4.9, -3.00) {$\vect{c}^{(N)}$};
    \end{scope}

    % ================= (iii) dependence measure =================
    \begin{scope}[xshift=0.2cm]
        \node[fn] (delta) at (6.6, -0.30) {$\delta$};
        \node[badge] at (delta.north east) {iii};
        \draw[->, thick, line-orange] (zj.east) -| (delta.north);
        \draw[->, thick, line-orange] (ck.east) -| (delta.south);
        \draw[->, thick, line-orange] (delta.east) -- node[below] {$M_{jk}$} (7.6, -0.30);
        \node[lab, align=right, anchor=east] at ([xshift=-4pt]delta.west) {Dependence\\measure};
    \end{scope}

    % ================= concept-dependence matrix M (d_z x t) =================
    \def\cm{0.35}
    \begin{scope}[xshift=-0.2cm]
        \foreach \rowlist [count=\ri from 0] in {
            {70,65,60,5,5,5},{5,10,5,75,70,10},{10,5,10,5,5,80},
            {5,5,5,5,5,5},{35,10,5,10,30,10}}{
            \foreach \val [count=\ci from 0] in \rowlist {
                \filldraw[fill=black!\val, cell] ({8.15+\ci*\cm}, {0.575-(\ri+1)*\cm}) rectangle ++(\cm, \cm);
            }
        }
        \draw[mat] (8.15, -1.175) rectangle (10.25, 0.575);
        \draw[hl] (9.20, -0.125) rectangle (9.55, 0.225);
        \node[left] at (8.15, 0.40) {$z_1$};
        \node[left, text=line-orange] at (8.15, 0.05) {$z_j$};
        \node[left] at (8.15, -1.00) {$z_{d_z}$};
        \node[below] at (8.325, -1.175) {$v_1$};
        \node[below, text=line-orange] at (9.375, -1.175) {$v_k$};
        \node[below] at (10.075, -1.175) {$v_t$};
        % groups of concepts (properties), above the matrix
        \draw[brace, g1] (8.17, 0.64) -- (9.18, 0.64);
        \draw[brace, g2] (9.22, 0.64) -- (9.88, 0.64);
        \draw[brace, g3] (9.92, 0.64) -- (10.23, 0.64);
        \node[text=g1] at (8.675, 0.93) {$\mathcal{F}_1$};
        \node[text=g2] at (9.55, 0.93) {$\mathcal{F}_2$};
        \node[text=g3] at (10.075, 0.93) {$\mathcal{F}_3$};
        \node[lab, anchor=south] at (9.2, 1.08) {Concept-dependence matrix $\mathbf{M}$\\{\color{black!55}$d_z \times t$}};
    \end{scope}

    % ================= optional grouping via alpha: M^F (d_z x m) =================
    \node[fn, minimum width=0.5cm] (alpha) at (10.80, -0.30) {$\alpha$};
    \draw[->, thick, dashed] (10.10, -0.30) -- (alpha.west);
    \draw[->, thick, dashed] (alpha.east) -- (11.50, -0.30);
    \node[note, anchor=north] at (10.80, -0.64) {factor\\pooling\\(optional)};
    \foreach \rowlist [count=\ri from 0] in {
        {65,5,5},{7,72,10},{8,5,80},{5,5,5},{17,20,10}}{
        \foreach \val [count=\ci from 0] in \rowlist {
            \filldraw[fill=black!\val, cell] ({11.55+\ci*0.42}, {0.575-(\ri+1)*\cm}) rectangle ++(0.42, \cm);
        }
    }
    \draw[mat] (11.55, -1.175) rectangle (12.81, 0.575);
    \node[text=g1] at (11.76, 0.93) {$\mathcal{F}_1$};
    \node[text=g2] at (12.18, 0.93) {$\mathcal{F}_2$};
    \node[text=g3] at (12.60, 0.93) {$\mathcal{F}_3$};
    \node[lab, anchor=south] at (12.18, 1.08) {$\mathbf{M}^{\mathcal{F}}$\\{\color{black!55}$d_z \times m$}};

    % ================= assessment =================
    \node[block, minimum width=4.0cm] (assess) at (10.5, -3.0) {Disentanglement assessment};
    \draw[->, thick] (8.85, -1.175) -- (8.85, -2.5);
    \draw[->, thick] (12.18, -1.175) -- (12.18, -2.5);

    % ================= (iv) description function =================
    \node[fn] (omega) at (9.6, 2.12) {$\Omega$};
    \node[badge] at (omega.north east) {iv};
    \node[lab, anchor=south] at ([yshift=4pt]omega.north) {Description function};
    \draw[->, thick] (6.8, 2.12) -- node[above, pos=0.2] {$\vect{z}^{(i)}$} (omega.west);
    % output: one concept per factor
    \node[anchor=west, inner sep=2pt] (desc) at ([xshift=0.6cm]omega.east)
        {$(\textcolor{g1}{v^*_1}, \textcolor{g2}{v^*_2}, \textcolor{g3}{v^*_3})$};
    \draw[->, thick] (omega.east) -- (desc.west);
    \draw[very thick, dashed, black!65] (5.4, 1.98) rectangle (6.78, 2.26);
    
\end{tikzpicture}
    }
    \caption{
    Overview of CANDID. 
    (i) The mappings $\psi_x$ and $\psi_v$ represent observations and concepts in a common space $\mathcal{E}$, where they can be compared. 
    (ii) The concept characterization function $\Phi$ uses this space to quantify, for each observation, the extent to which each concept of the vocabulary is expressed.
    (iii) A dependence measure $\delta$ estimates the statistical dependence between each latent dimension and each concept across the dataset, yielding the concept-dependence matrix $\mathbf{M}$; the orange path highlights the computation of a single entry $M_{jk}$.
    Optionally, concepts can be partitioned into factors, each collecting the concepts that express its values, and a pooling function $\alpha$ combines the dependencies on the concepts of each factor, yielding the factor-dependence matrix $\mathbf{M}^{\mathcal{F}}$.
    Disentanglement is then assessed on $\mathbf{M}$, at the level of concepts, or on $\mathbf{M}^{\mathcal{F}}$, at the level of factors.
    (iv) When factors are defined, the description function $\Omega$ maps the latent representation $\vect{z}^{(i)}$ of an observation, highlighted by the dashed row, to the concept $v^*_l$ it expresses for each factor $\mathcal{F}_l$.
    }
    \label{fig:proposed_method_general}
\end{figure}
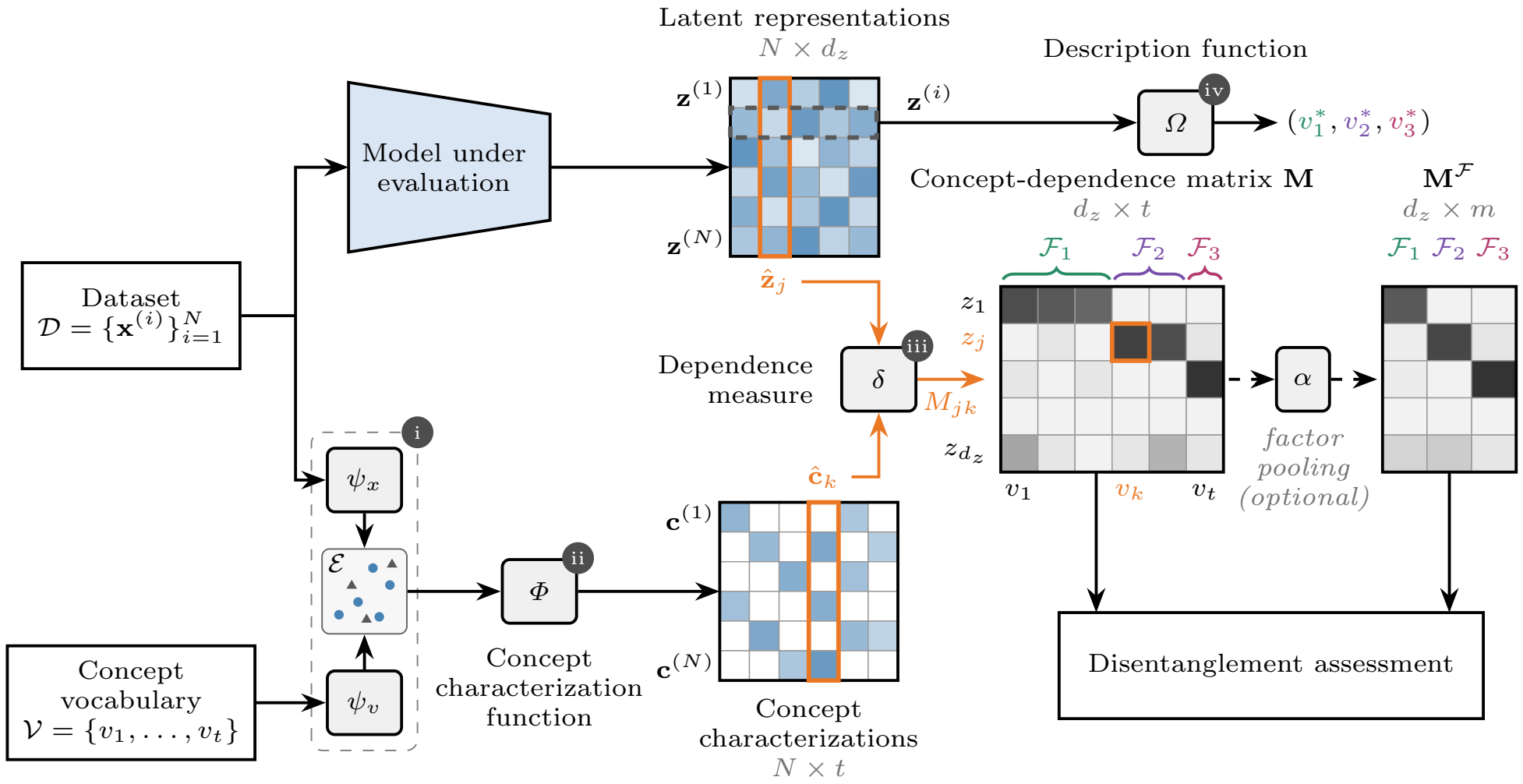

An overview of the framework is shown in Figure~\ref{fig:proposed_method_general}, and each component is detailed below.

Component (i) can be realized through a pair of functions $\psi_x: \mathbb{R}^{d_x} \rightarrow \mathcal{E}$ and $\psi_v: \mathcal{V} \rightarrow \mathcal{E}$ that map, respectively, an observation $\vect{x}$ and a concept $v \in \mathcal{V}$ into a common space $\mathcal{E}$, where they can be compared.

Component (ii) can be realized through a concept characterization function $\Phi: \mathcal{E} \times \mathcal{E}^{t} \rightarrow \mathbb{R}_{\geq 0}^{t}$, which maps the representation of an observation and those of the $t$ concepts to a vector of non-negative scores.
For each observation $\vect{x}^{(i)}$, this yields
\begin{equation}
    \vect{c}^{(i)} = \Phi\big(\psi_x(\vect{x}^{(i)}), \psi_v(v_1), \dots, \psi_v(v_t)\big),
\end{equation}
whose $k$-th entry $c_k^{(i)}$, for $k \in \{1, 2, \dots, t\}$, measures how strongly $v_k$ is expressed in $\vect{x}^{(i)}$, with $c_k^{(i)} = 0$ meaning that $v_k$ is not expressed.

Component (iii) can be realized through a dependence measure $\delta: \mathbb{R}^N \times \mathbb{R}^N \rightarrow \mathbb{R}_{\geq 0}$ that quantifies the statistical dependence between a latent dimension and a concept from their values observed across the dataset.
Let $\hat{\vect{z}}_j = (z_j^{(1)}, \dots, z_j^{(N)})^\top \in \mathbb{R}^N$ collect the values taken by the $j$-th latent dimension over the $N$ observations, and $\hat{\vect{c}}_k = (c_k^{(1)}, \dots, c_k^{(N)})^\top \in \mathbb{R}_{\geq 0}^N$ the corresponding values for the $k$-th concept $v_k$.
The framework estimates the dependence between each latent dimension and each concept as
\begin{equation}
    M_{jk} = \delta(\hat{\vect{z}}_j, \hat{\vect{c}}_k),
    \label{eq:concept_dependence}
\end{equation}
yielding a concept-dependence matrix $\mathbf{M} \in \mathbb{R}_{\geq 0}^{d_z \times t}$.
This matrix describes how the dependence on each concept is distributed across the latent dimensions, and vice versa.
It serves as the basis for the disentanglement assessment.

\begin{figure}[!h]
    \centering
    \scalebox{0.9}{
        \input{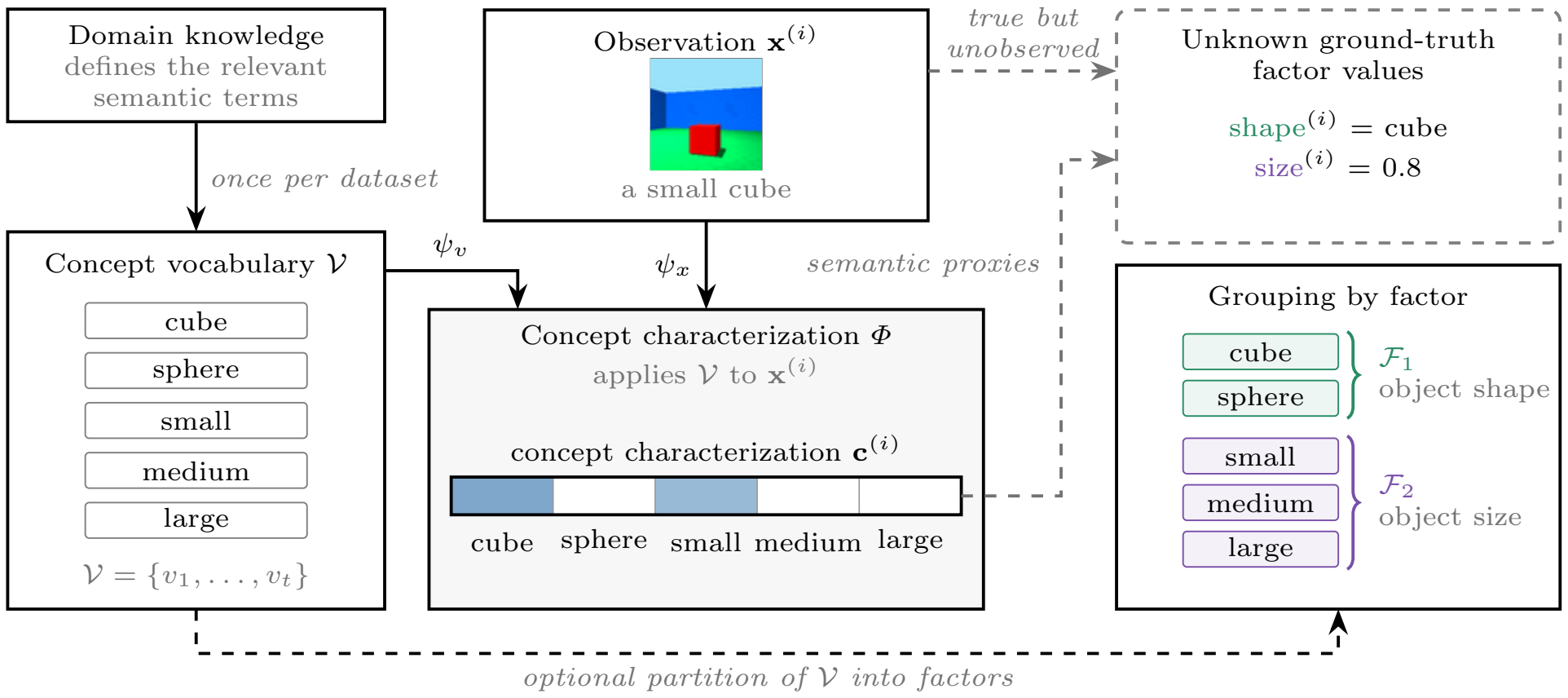}
    }
    \caption{
    Role of the concept vocabulary, illustrated on an observation from \textsc{3DShapes}. 
    The vocabulary $\mathcal{V}$ is defined once at the dataset level from domain knowledge. 
    Through $\psi_x$ and $\psi_v$, $\Phi$ applies it to each observation, yielding the concept characterization $\vect{c}^{(i)}$. 
    Its entries act as semantic proxies for the ground-truth values of the factors of variation, which are not available to the framework. 
    Optionally, the concepts can be partitioned into factors $\mathcal{F}_l$, each collecting the concepts that express its values.
    }
    \label{fig:vocabulary_repr}
\end{figure}

Different concepts in $\mathcal{V}$ may express different values of the same underlying factor of variation, as \emph{cube} and \emph{sphere} do for \emph{object shape}. Factors can thus be regarded as higher-level concepts, each grouping the concepts that express its values.
A latent dimension that encodes a factor is therefore expected to depend on all the concepts expressing its values, so that its dependence is distributed across several entries of its row of $\mathbf{M}$.
To account for this, we also assess disentanglement at the level of the factors, by partitioning the vocabulary into $m$ disjoint sets $\mathcal{F}_1, \dots, \mathcal{F}_m \subseteq \mathcal{V}$, each collecting the concepts that express the values of one factor.
When the factors are not known a priori, a set of plausible ones can be posited from domain knowledge about the data and the application.
Factors taking continuous values, such as \emph{object size}, can be mapped to a finite set of concepts through a discretization heuristic, e.g., by dividing their range into intervals described by terms like \emph{small}, \emph{medium}, and \emph{large}.
A graphical representation of the concept vocabulary and of its partition into factors is shown in Figure~\ref{fig:vocabulary_repr}.
The dependence between the $j$-th latent dimension and the $l$-th factor is then obtained through a pooling function $\alpha$ as
\begin{equation}
    M^{\mathcal{F}}_{jl} = \alpha\big(\{M_{jk} : v_k \in \mathcal{F}_l\}\big),
    \label{eq:factor_dependence}
\end{equation}
yielding a factor-dependence matrix $\mathbf{M}^{\mathcal{F}} \in \mathbb{R}_{\geq 0}^{d_z \times m}$.
The function $\alpha$ is only required to yield $0$ if and only if $z_j$ is independent of all the concepts in $\mathcal{F}_l$.
Disentanglement can thus be assessed on $\mathbf{M}$, at the level of concepts, and, when factors are defined, also on $\mathbf{M}^{\mathcal{F}}$, at the level of factors.

Finally, when factors are defined, component (iv) can be realized through a description function $\Omega : \mathbb{R}^{d_z} \to \mathcal{F}_1 \times \dots \times \mathcal{F}_m$, which assigns to the latent representation $\vect{z}^{(i)}$ of an observation the concept it expresses for each factor, i.e., $\Omega(\vect{z}^{(i)}) = (v^*_1, \dots, v^*_m)$ with $v^*_l \in \mathcal{F}_l$.
The function $\Omega$ is built from the latent representations and concept characterizations of a reference set of observations, such as $\mathcal{D}$ itself.

\section{Experimental Setup}
\label{sec:experimental_setup}
This section first describes the implementation of the framework, shared by all experiments, and then the two sets of experiments conducted to evaluate it.
The first set assesses whether the framework can evaluate disentanglement while relying only on a dataset-level concept vocabulary, by comparing its scores with those of established label-based metrics on annotated benchmark datasets.
The second assesses its applicability when no annotations are used at all, both as a disentanglement metric and as a tool to interpret the learned latent space and individual observations in terms of the vocabulary.

\subsection{Framework implementation}
We implement CANDID considering VAEs~\cite{kingma2013auto} as the model under evaluation, whose latent representations are given by the posterior means, $\vect{z}^{(i)} = \vect{\mu}(\vect{x}^{(i)}; \phi)$.
The components of the framework are realized through CLIP~\cite{radford2021learning}, SpLiCE~\cite{bhalla2024interpreting}, the normalized mutual information (MI), and a nearest centroid classifier~\cite{hastie2009elements}, as shown in Figure~\ref{fig:proposed_method_instantiated}.
Background on VAEs, CLIP, and SpLiCE is provided in Appendix~\ref{appendix_sec:background}.
In particular, (i) CLIP embeds observations and concepts into a shared space; (ii) SpLiCE yields, for each observation, a concept characterization $\vect{c}^{(i)}$, indicating which concepts it expresses and to what extent; and (iii) the normalized MI yields the concept-dependence matrix $\mathbf{M}$, indicating how strongly each latent dimension depends on each concept.
Since factors are defined in all our experiments, factor pooling also yields the factor-dependence matrix $\mathbf{M}^{\mathcal{F}}$, and disentanglement scores are computed from both matrices by adapting DCI and MIG.
Finally, (iv) the nearest centroid classifier realizes $\Omega$, assigning to each factor the concept whose centroid in the latent space is closest to the latent representation of the observation.

\subsubsection{Shared embedding space.}
Component (i) is implemented through CLIP (Appendix~\ref{appendix_subsec:clip}), with $\psi_x$ and $\psi_v$ given by its image encoder $f$ and text encoder $g$, respectively, and $\mathcal{E} = \mathbb{R}^{d_e}$.
Since CLIP is trained to align images with their textual descriptions, the embedding of an image tends to be more similar to those of the concepts it depicts than to those of unrelated ones.
As a result, the concept vocabulary can be specified freely in natural language, without annotated examples or concept-specific training.

\subsubsection{Concept characterization.}
Component (ii) is implemented through SpLiCE, with the concept dictionary built from the vocabulary as $\mathbf{V} = [\psi_v(v_1) \mid \cdots \mid \psi_v(v_t)]$.
As in SpLiCE, image and concept embeddings are normalized, centered, and renormalized, with the image mean computed over the dataset and the concept mean over the vocabulary.
The concept characterization $\vect{c}^{(i)}$ then collects the coefficients obtained by approximating $\psi_x(\vect{x}^{(i)})$ as a sparse, non-negative linear combination of the columns of $\mathbf{V}$, with sparsity controlled by a penalty weight $\lambda$ (see Eq.~\eqref{eq:splice} in Appendix~\ref{appendix_subsec:splice}).
The non-negativity of $\vect{c}^{(i)}$ matches the codomain of $\Phi$, and its sparsity drives to zero the coefficients of concepts that are not needed to reconstruct the image embedding, consistently with the interpretation of $c_k^{(i)} = 0$.
The value of $\lambda$ is selected independently for each dataset and vocabulary so that approximately $80\%$ of the coefficients are zero on average over the dataset.

In our implementation, the resulting problem is solved via ISTA~\cite{daubechies2004iterative}, where each iteration applies a gradient step on the reconstruction term followed by a soft-thresholding with threshold $2\lambda\eta$, restricted to non-negative values to enforce $\vect{c}^{(i)} \geq 0$~\cite{beck2009fast}.
The step size is set to $\eta = 1/L$, where $L = 2\sigma_{\max}^2$ is the Lipschitz constant of the gradient of the reconstruction term, with $\sigma_{\max}$ the largest singular value of $\mathbf{V}$.
This choice makes the objective non-increasing across iterations and guarantees convergence~\cite{beck2009fast}.
The algorithm runs for at most $40{,}000$ iterations and stops early when, for every observation, the $\ell_2$ norm of the change in the coefficients between consecutive iterations falls below $10^{-6}$.

\subsubsection{Concept-level dependence.}
Component (iii) is implemented through the MI, as it captures both linear and non-linear dependencies.
Since concepts differ in how frequently they occur in the dataset, and hence in the amount of information they carry, the MI is normalized by the entropy of the concept to make dependencies comparable across concepts,
\begin{equation}
    M_{jk} = \frac{I(\hat{\vect{z}}_j; \hat{\vect{c}}_k)}{H(\hat{\vect{c}}_k)}.
    \label{eq:dependence}
\end{equation}
MI and entropy are estimated on discretized variables.
Each latent dimension $\hat{\vect{z}}_j$ is discretized into $20$ equal-width bins, following common practice~\cite{locatello2019challenging}, whereas each $\hat{\vect{c}}_k$ is binarized, distinguishing the observations in which $v_k$ is expressed, i.e., $c_k^{(i)} > 0$, from those in which it is not.
Binarization reflects the interpretation of $c_k^{(i)} = 0$, and preliminary analyses showed that finer discretizations did not improve the results.
As both variables are discretized, $M_{jk} \in [0,1]$, where $M_{jk} = 0$ indicates that the $j$-th latent dimension and the $k$-th concept are independent at the chosen discretization, and $M_{jk} = 1$ that the concept is fully determined by the latent dimension.
Concepts with $H(\hat{\vect{c}}_k) = 0$, i.e., expressed in all the observations of $\mathcal{D}$ or in none, carry no information and would leave Eq.~\eqref{eq:dependence} undefined.
Such concepts are therefore discarded from the vocabulary.

\subsubsection{Factor-level dependence.}
The pooling function $\alpha$ is implemented as the entropy-weighted average of the entries of $\mathbf{M}$ corresponding to the concepts of each factor. Since $H(\hat{\vect{c}}_k)\, M_{jk} = I(\hat{\vect{z}}_j; \hat{\vect{c}}_k)$ from Eq.~\eqref{eq:dependence}, this amounts to the ratio between the total MI of $z_j$ with these concepts and their total entropy,
\begin{equation}
    M^{\mathcal{F}}_{jl} = \frac{\sum_{k:\, v_k \in \mathcal{F}_l} H(\hat{\vect{c}}_k)\, M_{jk}}{\sum_{k:\, v_k \in \mathcal{F}_l} H(\hat{\vect{c}}_k)} = \frac{\sum_{k:\, v_k \in \mathcal{F}_l} I(\hat{\vect{z}}_j; \hat{\vect{c}}_k)}{\sum_{k:\, v_k \in \mathcal{F}_l} H(\hat{\vect{c}}_k)},
    \label{eq:group}
\end{equation}
which extends the interpretation of $M_{jk}$ to the level of factors, while requiring only the quantities already computed for each concept.
Factors left with no concepts after discarding those with zero entropy are discarded as well.
As a weighted average, $M^{\mathcal{F}}_{jl}$ satisfies the requirements on $\alpha$, lies in $[0,1]$, and equals $1$ when $z_j$ determines all the concepts in $\mathcal{F}_l$.

\subsubsection{Disentanglement scores.}
The disentanglement assessment is implemented by adapting two established metrics, DCI and MIG, whose original definitions are recalled in Appendix~\ref{appendix_subsec:disent_metrics}, to the concept-dependence matrix.

The matrix $\mathbf{M}$ plays a role analogous to that of the importance matrix $\mathbf{R}$ in the DCI framework, with the dependence between latent dimensions and concepts measured through $\delta$ rather than derived from trained regressors.
With $\mathbf{P}$ and $\tilde{\mathbf{P}}$ obtained by row- and column-normalizing $\mathbf{M}$, as done for $\mathbf{R}$, the disentanglement and completeness criteria (Eqs.~\eqref{eq:dci_d} and~\eqref{eq:dci_c}) apply directly to $\mathbf{M}$, with the $t$ concepts in place of the $K$ factors of variation.

Similarly, since each entry of $\mathbf{M}$ is normalized by the entropy of the corresponding concept, just as the MI in the MIG definition (Eq.~\eqref{eq:mig}) is normalized by the entropy of the factor, the MIG can be computed directly from the columns of $\mathbf{M}$,
\begin{equation}
    \mathrm{MIG}_k = M_{j^* k} - M_{j^\circ k},
    \label{eq:mig_concept}
\end{equation}
where $j^*$ and $j^\circ$ index the largest and second-largest entries of the $k$-th column. The overall score is obtained by averaging over all concepts, i.e., $\mathrm{MIG} = \frac{1}{t}\sum_k \mathrm{MIG}_k$.
All the criteria are computed in the same way on $\mathbf{M}^{\mathcal{F}}$, with the $m$ factors in place of the $t$ concepts.

\begin{figure}[!t]
    \centering
    \scalebox{0.9}{
        \begin{tikzpicture}[
    >=Stealth,
    font=\scriptsize,
    block/.style={draw, fill=white, thick, align=center, minimum height=1.0cm, inner sep=4pt},
    fn/.style={draw, fill=black!6, thick, rounded corners=2pt, align=center,
               minimum width=0.7cm, minimum height=0.6cm, inner sep=2pt},
    badge/.style={circle, fill=black!70, text=white, font=\tiny, inner sep=0pt, minimum size=0.3cm},
    lab/.style={align=center},
    dim/.style={text=black!55},
    note/.style={font=\scriptsize\itshape, text=black!55, align=center},
    cell/.style={draw=black!40, line width=0.3pt},
    mat/.style={draw, thick},
    hl/.style={draw=line-orange, very thick},
    brace/.style={decorate, decoration={brace, amplitude=3pt}, thick},
]
    \definecolor{model-blue}{RGB}{219, 230, 245}
    \definecolor{line-orange}{RGB}{235, 120, 36}
    \definecolor{data-blue}{RGB}{70, 130, 180}
    \definecolor{g1}{RGB}{40, 140, 100}
    \definecolor{g2}{RGB}{120, 80, 170}
    \definecolor{g3}{RGB}{180, 60, 110}
    \node[block, minimum width=1.9cm] (data) at (-0.25, 0.3) {Dataset\\$\mathcal{D} = \{\vect{x}^{(i)}\}_{i=1}^{N}$};
    \node[block, minimum width=1.9cm] (vocab) at (-0.25, -3.35) {Concept\\vocabulary\\$\mathcal{V}=\{v_1, \dots, v_t\}$};
    \draw[thick, fill=model-blue] (1.8, 0.9) -- (3.7, 1.2) -- (3.7, 2.2) -- (1.8, 2.5) -- cycle;
    \node[lab] at (2.7, 1.7) {VAE encoder\\$q(\vect{z}|\vect{x}; \phi)$};
    \coordinate (model-w) at (1.8, 1.7);
    \coordinate (model-e) at (3.7, 1.7);
    \draw[dashed, black!50, rounded corners=3pt] (1.45, -3.80) rectangle (2.45, -0.80);
    \node[badge] at (2.45, -0.80) {i};
    \node[anchor=south, inner sep=2pt] at (1.95, -0.80) {CLIP};
    \node[fn] (psix) at (1.95, -1.25) {$f$};
    \node[fn] (psiv) at (1.95, -3.35) {$g$};
    \node[draw=black!60, fill=black!3, rounded corners=2pt, minimum size=0.8cm, inner sep=0pt] (E) at (1.95, -2.30) {};
    \node[anchor=north west, inner sep=1.5pt] at (E.north west) {$\mathbb{R}^{d_e}$};
    \foreach \dx/\dy in {0.16/0.14, 0.27/-0.02, -0.04/-0.10, 0.14/-0.25, -0.24/-0.24}
        \fill[data-blue] ([shift={(\dx,\dy)}]E.center) circle (0.045);
    \foreach \dx/\dy in {0.28/0.22, -0.20/-0.04, 0.02/-0.28}
        \fill[black!65] ([shift={(\dx,\dy+0.05)}]E.center) -- ++(-0.05,-0.085) -- ++(0.1,0) -- cycle;
    \begin{scope}[xshift=0.2cm]
        \node[fn] (phi) at (3.40, -2.30) {SpLiCE};
        \node[badge] at (phi.north east) {ii};
        \node[lab, anchor=north] at (3.40, -2.72) {Sparse,\\non-negative\\decomposition\\over $\mathbf{V}$};
    \end{scope}
    \coordinate (split) at (1.3, 0.3);
    \draw[thick] (data.east) -- (split);
    \draw[->, thick] (split) |- (model-w);
    \draw[->, thick] (split) |- (psix.west);
    \draw[->, thick] (vocab.east) -- (psiv.west);
    \draw[->, thick] (psix.south) -- (E.north);
    \draw[->, thick] (psiv.north) -- node[right, inner sep=2pt] {$\mathbf{V}$} (E.south);
    \draw[->, thick] (E.east) -- (phi.west);
    \def\cz{0.28}
    \begin{scope}[xshift=0.4cm]
        \foreach \rowlist [count=\ri from 0] in {
            {25,70,40,85,20},{55,30,80,45,65},{85,50,20,60,35},
            {30,75,55,25,80},{65,25,45,85,30},{45,60,85,35,55}}{
            \foreach \val [count=\ci from 0] in \rowlist {
                \filldraw[fill=data-blue!\val, cell] ({5.0+\ci*\cz}, {2.54-(\ri+1)*\cz}) rectangle ++(\cz, \cz);
            }
        }
        \draw[mat] (5.0, 0.86) rectangle (6.4, 2.54);
        \draw[hl] (5.28, 0.86) rectangle (5.56, 2.54);
        \node[lab, anchor=south] at (5.7, 2.60) {Latent representations\\{\color{black!55}$N \times d_z$}};
        \node[text=line-orange] (zj) at (5.42, 0.62) {$\hat{\vect{z}}_j$};
        \draw[->, thick] (model-e) -- node[above] {$\vect{\mu}(\vect{x}; \phi)$} (5.0, 1.7);
        \node[left, inner sep=1pt] at (5.0, 2.40) {$\vect{z}^{(1)}$};
        \node[left, inner sep=1pt] at (5.0, 1.00) {$\vect{z}^{(N)}$};
    \end{scope}
    \begin{scope}[xshift=0.4cm]
        \foreach \rowlist [count=\ri from 0] in {
            {60,0,0,0,45,0},{0,55,0,70,0,40},{0,0,65,0,50,0},
            {50,0,0,65,0,0},{0,70,0,0,55,35},{0,0,45,80,0,0}}{
            \foreach \val [count=\ci from 0] in \rowlist {
                \filldraw[fill=data-blue!\val, cell] ({4.9+\ci*\cz}, {-1.46-(\ri+1)*\cz}) rectangle ++(\cz, \cz);
            }
        }
        \draw[mat] (4.9, -3.14) rectangle (6.58, -1.46);
        \draw[hl] (5.74, -3.14) rectangle (6.02, -1.46);
        \node[lab, anchor=north] at (5.74, -3.20) {SpLiCE\\coefficients\\{\color{black!55}$N \times t$}};
        \node[text=line-orange] (ck) at (5.88, -1.22) {$\hat{\vect{c}}_k$};
        \draw[->, thick] (phi.east) -- (4.9, -2.3);
        \node[left, inner sep=1pt] at (4.9, -1.60) {$\vect{c}^{(1)}$};
        \node[left, inner sep=1pt] at (4.9, -3.00) {$\vect{c}^{(N)}$};
    \end{scope}
    \begin{scope}[xshift=0.2cm]
        \node[fn] (delta) at (6.6, -0.30) {MI};
        \node[badge] at (delta.north east) {iii};
        \draw[->, thick, line-orange] (zj.east) -| (delta.north);
        \draw[->, thick, line-orange] (ck.east) -| (delta.south);
        \draw[->, thick, line-orange] (delta.east) -- node[below] {$M_{jk}$} (7.6, -0.30);
        \node[lab, align=right, anchor=east] at ([xshift=-4pt]delta.west) {Normalized\\mutual\\information};
    \end{scope}
    \def\cm{0.35}
    \begin{scope}[xshift=-0.2cm]
        \foreach \rowlist [count=\ri from 0] in {
            {70,65,60,5,5,5},{5,10,5,75,70,10},{10,5,10,5,5,80},
            {5,5,5,5,5,5},{35,10,5,10,30,10}}{
            \foreach \val [count=\ci from 0] in \rowlist {
                \filldraw[fill=black!\val, cell] ({8.15+\ci*\cm}, {0.575-(\ri+1)*\cm}) rectangle ++(\cm, \cm);
            }
        }
        \draw[mat] (8.15, -1.175) rectangle (10.25, 0.575);
        \draw[hl] (9.20, -0.125) rectangle (9.55, 0.225);
        \node[left] at (8.15, 0.40) {$z_1$};
        \node[left, text=line-orange] at (8.15, 0.05) {$z_j$};
        \node[left] at (8.15, -1.00) {$z_{d_z}$};
        \node[below] at (8.325, -1.175) {$v_1$};
        \node[below, text=line-orange] at (9.375, -1.175) {$v_k$};
        \node[below] at (10.075, -1.175) {$v_t$};
        \draw[brace, g1] (8.17, 0.64) -- (9.18, 0.64);
        \draw[brace, g2] (9.22, 0.64) -- (9.88, 0.64);
        \draw[brace, g3] (9.92, 0.64) -- (10.23, 0.64);
        \node[text=g1] at (8.675, 0.93) {$\mathcal{F}_1$};
        \node[text=g2] at (9.55, 0.93) {$\mathcal{F}_2$};
        \node[text=g3] at (10.075, 0.93) {$\mathcal{F}_3$};
        \node[lab, anchor=south] at (9.2, 1.08) {Concept-dependence matrix $\mathbf{M}$\\{\color{black!55}$d_z \times t$}};
    \end{scope}
    \node[fn, minimum width=0.5cm] (alpha) at (10.80, -0.30) {$\alpha$};
    \draw[->, thick, dashed] (10.10, -0.30) -- (alpha.west);
    \draw[->, thick, dashed] (alpha.east) -- (11.50, -0.30);
    \node[note, anchor=north] at (10.80, -0.64) {factor\\pooling\\(optional)};
    \foreach \rowlist [count=\ri from 0] in {
        {65,5,5},{7,72,10},{8,5,80},{5,5,5},{17,20,10}}{
        \foreach \val [count=\ci from 0] in \rowlist {
            \filldraw[fill=black!\val, cell] ({11.55+\ci*0.42}, {0.575-(\ri+1)*\cm}) rectangle ++(0.42, \cm);
        }
    }
    \draw[mat] (11.55, -1.175) rectangle (12.81, 0.575);
    \node[text=g1] at (11.76, 0.93) {$\mathcal{F}_1$};
    \node[text=g2] at (12.18, 0.93) {$\mathcal{F}_2$};
    \node[text=g3] at (12.60, 0.93) {$\mathcal{F}_3$};
    \node[lab, anchor=south] at (12.18, 1.08) {$\mathbf{M}^{\mathcal{F}}$\\{\color{black!55}$d_z \times m$}};
    \node[block, minimum width=4.0cm] (assess) at (10.5, -3.0) {Disentanglement assessment\\[1pt]{\color{black!55}D and C (DCI), MIG}};
    \draw[->, thick] (8.85, -1.175) -- (8.85, -2.5);
    \draw[->, thick] (12.18, -1.175) -- (12.18, -2.5);

    % ================= (iv) nearest centroid =================
    \node[fn] (omega) at (9.6, 2.12) {Nearest\\centroid};
    \node[badge] at (omega.north east) {iv};
    \node[lab, anchor=south] at ([yshift=4pt]omega.north) {Concept-based description};
    \draw[->, thick] (6.8, 2.12) -- node[above, pos=0.2] {$\vect{z}^{(i)}$} (omega.west);
    \node[anchor=west, inner sep=2pt] (desc) at ([xshift=0.6cm]omega.east)
        {$(\textcolor{g1}{v^*_1}, \textcolor{g2}{v^*_2}, \textcolor{g3}{v^*_3})$};
    \draw[->, thick] (omega.east) -- (desc.west);
    \draw[very thick, dashed, black!65] (5.4, 1.98) rectangle (6.78, 2.26);
\end{tikzpicture}
    }
    \caption{
    Implementation of CANDID.
    The latent representations are given by the posterior means of the VAE encoder. 
    (i) The CLIP image and text encoders $f$ and $g$ realize $\psi_x$ and $\psi_v$, with $\mathcal{E} = \mathbb{R}^{d_e}$; the text embeddings of the concept vocabulary $\mathcal{V}$ form the concept dictionary $\mathbf{V}$. 
    (ii) SpLiCE realizes $\Phi$, decomposing each image embedding into a sparse, non-negative combination of the columns of $\mathbf{V}$. 
    (iii) The MI normalized by the entropy of the concept realizes $\delta$; the orange path highlights the computation of a single entry $M_{jk}$. The pooling function $\alpha$ computes the entropy-weighted average of the entries of $\mathbf{M}$ associated with the concepts of each factor, yielding $\mathbf{M}^{\mathcal{F}}$. 
    Disentanglement is then assessed on both $\mathbf{M}$ and $\mathbf{M}^{\mathcal{F}}$ through the D and C criteria of DCI and through MIG.
    (iv) A nearest centroid classifier realizes $\Omega$, assigning to the latent representation $\vect{z}^{(i)}$, highlighted by the dashed row, the concept $v^*_l$ whose centroid is closest, for each factor $\mathcal{F}_l$.
    }
    \label{fig:proposed_method_instantiated}
\end{figure}
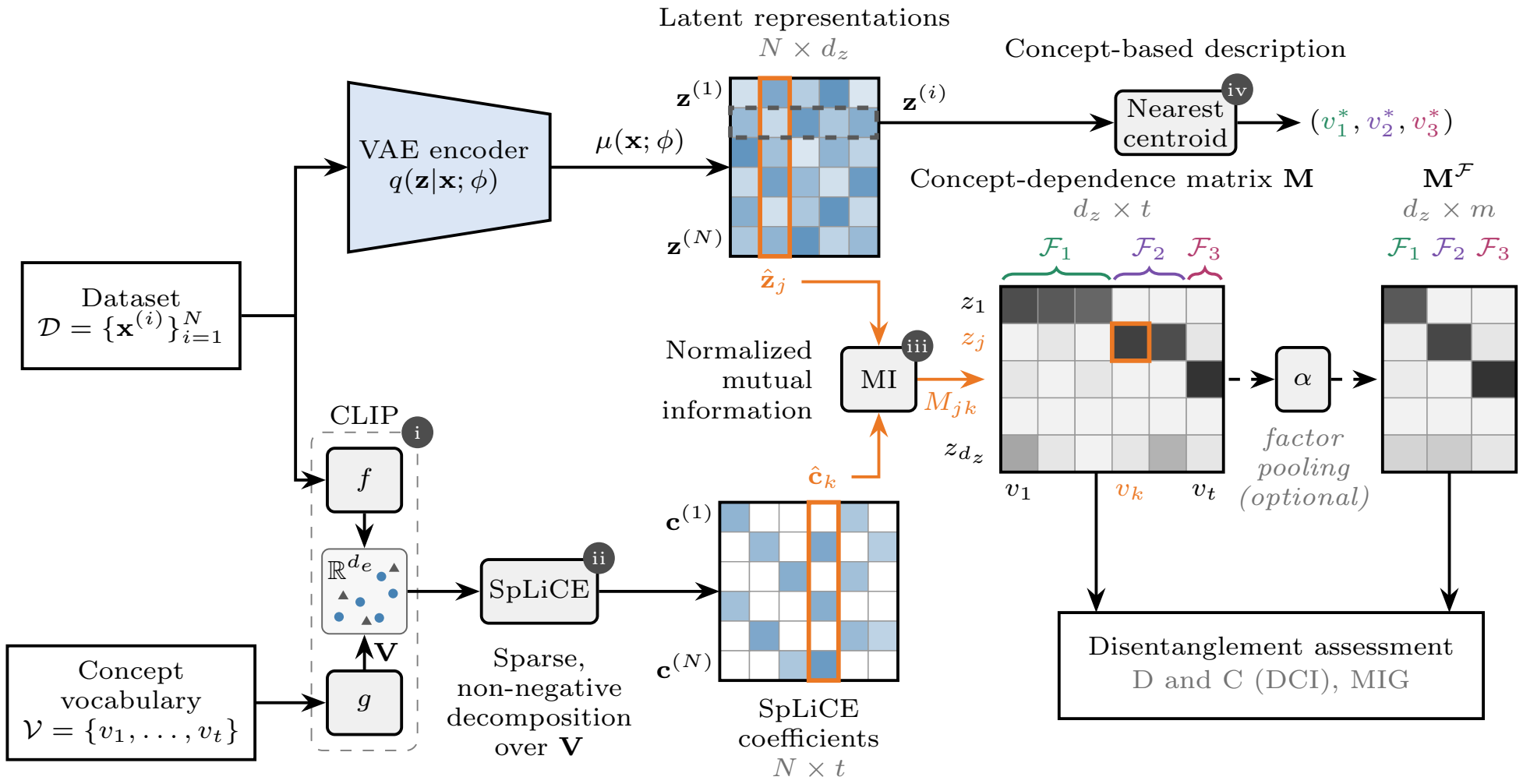

\subsubsection{Concept-based description.}
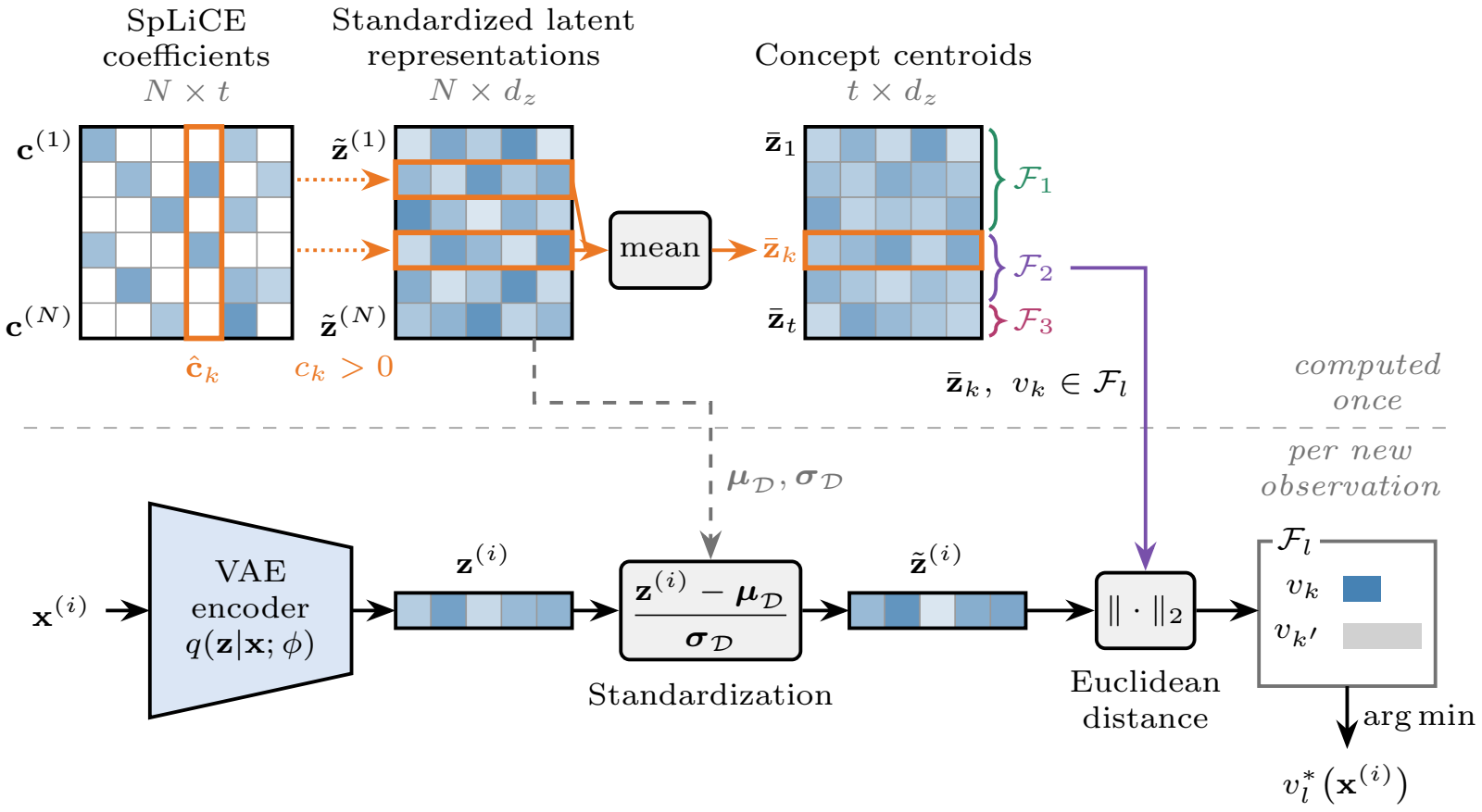
\begin{figure}[t!]
    \centering
    \scalebox{0.9}{
        \begin{tikzpicture}[
    >=Stealth,
    font=\scriptsize,
    block/.style={draw, fill=white, thick, align=center, minimum height=1.0cm, inner sep=4pt},
    fn/.style={draw, fill=black!6, thick, rounded corners=2pt, align=center,
               minimum width=0.7cm, minimum height=0.6cm, inner sep=2pt},
    lab/.style={align=center},
    note/.style={font=\scriptsize\itshape, text=black!55, align=center},
    cell/.style={draw=black!40, line width=0.3pt},
    mat/.style={draw, thick},
    hl/.style={draw=line-orange, very thick},
    brace/.style={decorate, decoration={brace, amplitude=3pt}, thick},
]
    \definecolor{model-blue}{RGB}{219, 230, 245}
    \definecolor{line-orange}{RGB}{235, 120, 36}
    \definecolor{data-blue}{RGB}{70, 130, 180}
    \definecolor{g1}{RGB}{40, 140, 100}
    \definecolor{g2}{RGB}{120, 80, 170}
    \definecolor{g3}{RGB}{180, 60, 110}
    \def\cz{0.28}
    \def\cm{0.35}

    % ================= dataset level (computed once) =================
    % SpLiCE coefficients, same values as in Figure 2; column k highlighted
    \foreach \rowlist [count=\ri from 0] in {
        {60,0,0,0,45,0},{0,55,0,70,0,40},{0,0,65,0,50,0},
        {50,0,0,65,0,0},{0,70,0,0,55,35},{0,0,45,0,80,0}}{
        \foreach \val [count=\ci from 0] in \rowlist {
            \filldraw[fill=data-blue!\val, cell] ({0.0+\ci*\cz}, {2.54-(\ri+1)*\cz}) rectangle ++(\cz, \cz);
        }
    }
    \draw[mat] (0.0, 0.86) rectangle (1.68, 2.54);
    \draw[hl] (0.84, 0.86) rectangle (1.12, 2.54);
    \node[lab, anchor=south] at (0.84, 2.60) {SpLiCE\\coefficients\\{\color{black!55}$N \times t$}};
    \node[text=line-orange] at (0.98, 0.62) {$\hat{\vect{c}}_k$};
    \node[left, inner sep=1pt] at (0.0, 2.40) {$\vect{c}^{(1)}$};
    \node[left, inner sep=1pt] at (0.0, 1.00) {$\vect{c}^{(N)}$};

    % selection of the observations expressing v_k
    \foreach \y in {2.12, 1.56}
        \draw[->, thick, line-orange, densely dotted] (1.72, \y) -- (2.46, \y);
    \node[text=line-orange] at (2.09, 0.62) {$c_k > 0$};

    % standardized latent representations, same values as in Figure 2
    \foreach \rowlist [count=\ri from 0] in {
        {25,70,40,85,20},{55,30,80,45,65},{85,50,20,60,35},
        {30,75,55,25,80},{65,25,45,85,30},{45,60,85,35,55}}{
        \foreach \val [count=\ci from 0] in \rowlist {
            \filldraw[fill=data-blue!\val, cell] ({2.5+\ci*\cz}, {2.54-(\ri+1)*\cz}) rectangle ++(\cz, \cz);
        }
    }
    \draw[mat] (2.5, 0.86) rectangle (3.9, 2.54);
    \foreach \r in {1, 3}
        \draw[hl] (2.5, {2.54-(\r+1)*\cz}) rectangle (3.9, {2.54-\r*\cz});
    \node[left, inner sep=1pt] at (2.5, 2.40) {$\tilde{\vect{z}}^{(1)}$};
    \node[left, inner sep=1pt] at (2.5, 1.00) {$\tilde{\vect{z}}^{(N)}$};
    \node[lab, anchor=south] at (3.2, 2.60) {Standardized latent\\representations\\{\color{black!55}$N \times d_z$}};

    % mean of the selected rows
    \node[fn] (mean) at (4.6, 1.56) {mean};
    \coordinate (join) at ($(mean.west)+(-0.18, 0)$);
    \foreach \y in {2.12, 1.56}
        \draw[thick, line-orange] (3.9, \y) -- (join);
    \draw[->, thick, line-orange] (join) -- (mean.west);

    % concept centroids, one row per concept, grouped by factor
    \foreach \rowlist [count=\ri from 0] in {
        {35,60,30,75,25},{50,40,65,55,45},{70,35,45,40,60},
        {43,55,73,35,67},{60,45,30,50,40},{30,70,55,45,35}}{
        \foreach \val [count=\ci from 0] in \rowlist {
            \filldraw[fill=data-blue!\val, cell] ({5.75+\ci*\cz}, {2.54-(\ri+1)*\cz}) rectangle ++(\cz, \cz);
        }
    }
    \draw[mat] (5.75, 0.86) rectangle (7.15, 2.54);
    \draw[hl] (5.75, 1.42) rectangle (7.15, 1.70);
    \node[lab, anchor=south] at (6.45, 2.60) {Concept centroids\\{\color{black!55}$t \times d_z$}};
    \node[left, inner sep=1pt] at (5.75, 2.40) {$\bar{\vect{z}}_1$};
    \node[left, inner sep=1pt, text=line-orange] (zk) at (5.75, 1.56) {$\bar{\vect{z}}_k$};
    \node[left, inner sep=1pt] at (5.75, 1.00) {$\bar{\vect{z}}_t$};
    \draw[->, thick, line-orange] (mean.east) -- (zk.west);
    \draw[brace, g1] (7.21, 2.52) -- (7.21, 1.72);
    \draw[brace, g2] (7.21, 1.68) -- (7.21, 1.16);
    \draw[brace, g3] (7.21, 1.12) -- (7.21, 0.88);
    \node[text=g1] at (7.57, 2.12) {$\mathcal{F}_1$};
    \node[text=g2] (F2) at (7.57, 1.42) {$\mathcal{F}_2$};
    \node[text=g3] at (7.57, 1.00) {$\mathcal{F}_3$};

    % ================= separator =================
    \draw[dashed, black!35] (-0.45, 0.15) -- (10.9, 0.15);
    \node[note, anchor=south east] at (10.9, 0.18) {computed\\once};
    \node[note, anchor=north east] at (10.9, 0.12) {per new\\observation};

    % ================= observation level =================
    \node (obs) at (-0.15, -1.3) {$\vect{x}^{(i)}$};
    \draw[thick, fill=model-blue] (0.55, -2.15) -- (2.15, -1.8) -- (2.15, -0.8) -- (0.55, -0.45) -- cycle;
    \node[lab] at (1.35, -1.3) {VAE\\encoder\\$q(\vect{z}|\vect{x}; \phi)$};
    \draw[->, thick] (obs.east) -- (0.55, -1.3);

    \foreach \val [count=\ci from 0] in {40,75,30,55,60}
        \filldraw[fill=data-blue!\val, cell] ({2.5+\ci*\cz}, -1.44) rectangle ++(\cz, \cz);
    \draw[mat] (2.5, -1.44) rectangle (3.9, -1.16);
    \node[anchor=south] at (3.2, -1.12) {$\vect{z}^{(i)}$};
    \draw[->, thick] (2.15, -1.3) -- (2.5, -1.3);

    \node[fn] (zscore) at (5.0, -1.3) {$\dfrac{\vect{z}^{(i)} - \boldsymbol{\mu}_{\mathcal{D}}}{\boldsymbol{\sigma}_{\mathcal{D}}}$};
    \node[lab, anchor=north] at ($(zscore.south)+(0, -0.06)$) {Standardization};
    \draw[->, thick] (3.9, -1.3) -- (zscore.west);
    \draw[->, thick, dashed, black!55] (3.6, 0.86) -- (3.6, 0.35) -- (5.0, 0.35)
        -- node[right, text=black!55] {$\boldsymbol{\mu}_{\mathcal{D}}, \boldsymbol{\sigma}_{\mathcal{D}}$} (zscore.north);

    \foreach \val [count=\ci from 0] in {55,85,20,65,70}
        \filldraw[fill=data-blue!\val, cell] ({6.1+\ci*\cz}, -1.44) rectangle ++(\cz, \cz);
    \draw[mat] (6.1, -1.44) rectangle (7.5, -1.16);
    \node[anchor=south] at (6.8, -1.12) {$\tilde{\vect{z}}^{(i)}$};
    \draw[->, thick] (zscore.east) -- (6.1, -1.3);

    \node[fn] (dist) at (8.45, -1.3) {$\| \cdot \|_{2}$};
    \node[lab, anchor=north] at (8.45, -1.66) {Euclidean\\distance};
    \draw[->, thick] (7.5, -1.3) -- (dist.west);
    \draw[->, thick, g2] (F2.east) -- (8.45, 1.42) -- (dist.north);
    \node[left] at (8.45, 0.5) {$\bar{\vect{z}}_k,\ v_k \in \mathcal{F}_l$};

    % distances of the concepts of the factor, nearest in blue
    \draw[thick, black!55] (9.35, -1.9) rectangle (10.75, -0.75);
    \node[fill=white, inner sep=1pt, anchor=west] at (9.45, -0.75) {$\mathcal{F}_l$};
    \node[anchor=east] at (9.97, -1.13) {$v_k$};
    \node[anchor=east] at (9.97, -1.50) {$v_{k'}$};
    \fill[data-blue] (10.02, -1.23) rectangle ++(0.3, 0.2);
    \fill[black!18] (10.02, -1.60) rectangle ++(0.62, 0.2);
    \draw[->, thick] (dist.east) -- (9.35, -1.3);

    % assigned concept, below the distances
    \draw[->, thick] (10.05, -1.9) -- node[right] {arg\,min} (10.05, -2.4);
    \node[anchor=north] (out) at (10.05, -2.4) {$v^{*}_l\big(\vect{x}^{(i)}\big)$};
\end{tikzpicture}
    }
    \caption{
    Concept-based description of a latent representation. 
    Top: quantities computed once. The observations expressing $v_k$, i.e., with a positive SpLiCE coefficient for it, select the rows of the standardized latent representations whose mean yields the centroid $\bar{\vect{z}}_k$; the orange path highlights this computation for a single concept $v_k$.
    Bottom: steps repeated for each new observation. The latent representation $\vect{z}^{(i)}$ is standardized with the statistics $\boldsymbol{\mu}_{\mathcal{D}}$ and $\boldsymbol{\sigma}_{\mathcal{D}}$, and each factor $\mathcal{F}_l$ is assigned the concept whose centroid is nearest to $\tilde{\vect{z}}^{(i)}$, as in Eq.~\eqref{eq:nearest_centroid}.}
    \label{fig:interpretation_pipeline}
\end{figure}

Component (iv) is implemented through a nearest centroid classifier~\cite{hastie2009elements} in the latent space, built on the observations of $\mathcal{D}$, or of a representative subset of it.
First, each latent dimension is standardized to zero mean and unit variance, so that all dimensions share a common scale.
Denoting by $\boldsymbol{\mu}_{\mathcal{D}}, \boldsymbol{\sigma}_{\mathcal{D}} \in \mathbb{R}^{d_z}$ the per-dimension mean and standard deviation of the latent representations of these observations, the standardized latent representation of $\vect{x}^{(i)}$ is $\tilde{\vect{z}}^{(i)} = (\vect{z}^{(i)} - \boldsymbol{\mu}_{\mathcal{D}}) / \boldsymbol{\sigma}_{\mathcal{D}}$, with element-wise division.
Each concept $v_k$ is then represented by its latent prototype, given by the centroid $\bar{\vect{z}}_k \in \mathbb{R}^{d_z}$ of the standardized latent representations of the observations expressing $v_k$, i.e., those with $c_k^{(i)} > 0$.
Given a new observation $\vect{x}^{(i)}$, $\Omega$ assigns to each factor $\mathcal{F}_l$ the concept with the nearest centroid,
\begin{equation}
    v^{*}_l\big(\vect{x}^{(i)}\big) = \arg\min_{v_k \in \mathcal{F}_l} \big\| \tilde{\vect{z}}^{(i)} - \bar{\vect{z}}_k \big\|_2,
    \label{eq:nearest_centroid}
\end{equation}
so that $\Omega(\vect{z}^{(i)}) = (v^*_1, \dots, v^*_m)$.
Since statistics and centroids are computed in advance, describing a new observation requires only its latent representation, without computing its concept characterization.
The procedure is illustrated in Figure~\ref{fig:interpretation_pipeline}.

\subsection{Experiments on annotated benchmark datasets}
In the first set of experiments, we consider three established disentanglement benchmark datasets, namely \textsc{3DShapes}~\cite{kim2018disentangling}, a synthetic dataset of rendered 3D scenes; \textsc{dSprites}~\cite{higgins2017betavae}, a synthetic dataset of 2D shapes; and \textsc{MPI3D-Real}~\cite{gondal2019transfer}, a dataset of real-world images of a robotic arm manipulating an object.
Their factors of variation are summarized in Table~\ref{tab:datasets}.
In all of them, every observation is annotated with one value for each factor of variation.
These annotations allow label-based metrics to be computed, so that the scores obtained through CANDID can be directly compared with theirs.

\begin{table}[h!]
\centering
\caption{Benchmark datasets and their factors of variation. Numbers in parentheses indicate the number of values each factor takes.}
\label{tab:datasets}
\begin{tabular}{lp{0.65\linewidth}}
\toprule
Dataset & Factors of variation \\
\midrule
\textsc{3DShapes} & floor hue (10), wall hue (10), object hue (10), scale (8), shape (4), orientation (15) \\
\textsc{dSprites} & shape (3), scale (6), orientation (40), $x$-position (32), $y$-position (32) \\
\textsc{MPI3D-Real} & object color (6), object shape (6), object size (2), camera height (3), background color (3), horizontal axis (40), vertical axis (40) \\
\bottomrule
\end{tabular}
\end{table}

To make this comparison fair, the concept vocabulary of each dataset is derived from its factors of variation and from the values they take, with the concepts describing the values of the $l$-th factor forming $\mathcal{F}_l$.
Factors whose values correspond to distinct categories are mapped one-to-one to concepts, with each value described in natural language.
For factors whose values sample an underlying continuous quantity, adjacent values are hard to distinguish through natural language, so ranges of them are instead mapped to a single concept.
For instance, in \textsc{3DShapes}, whose vocabulary is reported in Table~\ref{tab:vocab_3dshapes}, \emph{floor hue} and \emph{shape} are mapped one-to-one, whereas the $15$ values of \emph{orientation} and the $8$ values of \emph{scale} are each described by $3$ concepts, e.g., \emph{small}, \emph{medium-sized}, and \emph{large object} for \emph{scale}.
The vocabularies of \textsc{dSprites} and \textsc{MPI3D-Real}, built following the same rationale, are reported in Tables~\ref{tab:vocab_dsprites} and~\ref{tab:vocab_mpi3dreal} (Appendix~\ref{app:vocabularies}).

\begin{table}[h!]
\centering
\caption{Concept vocabulary for \textsc{3DShapes}.}
\label{tab:vocab_3dshapes}
\scalebox{0.9}{
    \begin{tabular}{ll}
    \toprule
    \textbf{Factor} & \textbf{Concepts} \\
    \midrule
    floor hue   & red floor, orange floor, yellow floor, green floor, \\
                & cyan-green floor, cyan floor, blue floor, indigo floor, \\
                & violet floor, magenta floor \\
    \addlinespace
    wall hue    & red wall, orange wall, yellow wall, green wall, \\
                & cyan-green wall, cyan wall, blue wall, indigo wall, \\
                & violet wall, magenta wall \\
    \addlinespace
    object hue  & red object, orange object, yellow object, green object, \\
                & cyan-green object, cyan object, blue object, indigo object, \\
                & violet object, magenta object \\
    \addlinespace
    scale       & small object, medium-sized object, large object \\
    \addlinespace
    shape       & cube, cylinder, sphere, capsule \\
    \addlinespace
    orientation & room seen from the left, room seen from straight ahead, \\
                & room seen from the right \\
    \bottomrule
    \end{tabular}
}
\end{table}

As label-based metrics, we consider the disentanglement (DCI-D) and completeness (DCI-C) criteria of DCI, with the importance matrix obtained by fitting a linear regressor for each factor of variation on the latent representation, and MIG, with the latent dimensions discretized into $20$ equal-width bins following~\cite{locatello2019challenging}.
Each metric assigns a score to every model, thereby inducing a ranking among them.
These rankings serve as a reference, and we assess whether the rankings induced by the corresponding scores of the framework correlate positively with them.
The instance-level annotations are used exclusively to compute the reference scores and are never accessed by CANDID.

We consider three models under evaluation, chosen to span different levels of disentanglement quality.
The first is a vanilla autoencoder (AE)~\cite{bishop2024deep}, trained with a purely reconstructive objective and thus imposing no disentanglement constraint.
The second is a $\beta$-VAE~\cite{higgins2017betavae} with $\beta = 1$, which corresponds to the original VAE objective~\cite{kingma2013auto} without additional disentanglement pressure, and is hereafter referred to as VAE.
The third is AdaGVAE~\cite{locatello2020weakly}, a strongly disentangled counterpart trained with weak supervision in the form of pairs of observations differing in a single ground-truth factor.
For all models, the architecture follows~\cite{locatello2020weakly,higgins2017betavae,kim2018disentangling,kumar2017variational,chen2018isolating} and is reported in Table~\ref{tab:architecture}.
Since all models share the same architecture and optimization procedure, they differ only in their training objective and supervision, and thus in the disentanglement pressure exerted on the latent representations they infer.
The expected ordering in disentanglement quality is therefore
\[
    \text{AE} < \text{VAE} < \text{AdaGVAE}.
\]

\begin{table}[htbp]
\centering
\caption{Encoder and decoder architecture following~\cite{locatello2020weakly}.}
\label{tab:architecture}
\begin{tabular}{l@{\hspace{1cm}}l}
\toprule
\textbf{Encoder} & \textbf{Decoder} \\
\midrule
Input: $64 \times 64 \times$ n. channels & Input: $\mathbb{R}^{10}$ \\
$4\times4$ conv, 32 ReLU, stride 2 & FC, 256 ReLU \\
$4\times4$ conv, 32 ReLU, stride 2 & FC, $4\times4\times64$ ReLU \\
$4\times4$ conv, 64 ReLU, stride 2 & $4\times4$ upconv, 64 ReLU, stride 2 \\
$4\times4$ conv, 64 ReLU, stride 2 & $4\times4$ upconv, 32 ReLU, stride 2 \\
Full-connected (FC) 256, ReLU & $4\times4$ upconv, 32 ReLU, stride 2\\
FC $2\times10$ & $4\times4$ upconv, n. channels, stride 2 \\
\bottomrule
\end{tabular}
\end{table}

All models are trained following~\cite{locatello2020weakly}, using the Adam optimizer with learning rate $10^{-4}$, $\beta_1 = 0.9$, and $\beta_2 = 0.999$, a batch size of $64$, and $300{,}000$ training steps.
The reconstruction term uses a Gaussian likelihood, and the latent space has dimension $d_z = 10$.
Each model is trained with $20$ different random seeds for weight initialization, shared across AE, VAE, and AdaGVAE, to assess the robustness of the reported scores.

\subsection{Experiments on \textsc{CelebA} without annotations}
In the second set of experiments, we consider \textsc{CelebA}~\cite{liu2015faceattributes}, a large-scale dataset of real-world facial images, disregarding its attribute annotations.
As would be done in practice in the absence of annotations, the concept vocabulary is selected according to the characteristics expected to be present in the dataset.
It comprises $22$ concepts organized a priori into $9$ factors, and is reported in Table~\ref{tab:vocab_celeba} (Appendix~\ref{app:vocabularies}).

This experiment pursues three goals, namely verifying whether the scores computed through CANDID reflect the expected ordering of disentanglement quality among the models, interpreting the learned latent space through the concept-dependence and factor-dependence matrices, and describing individual observations through the concepts their latent representations express.

Since models requiring any form of labeling of the factors of variation, such as AdaGVAE, cannot be trained in this setting, we consider an AE, a VAE, and a $\beta$-VAE with $\beta = 5$.
The expected ordering in disentanglement quality is therefore
\[
    \text{AE} < \text{VAE} < \beta\text{-VAE}.
\]
The encoder is a ResNet-18~\cite{he2016deep} and the decoder its mirrored counterpart, with $d_z = 10$.
All models are trained for $40$ epochs with a batch size of $128$, using a linear KL warm-up schedule~\cite{bowman2016generating} over the first $10$ epochs for the VAE and the $\beta$-VAE, and a cosine annealing schedule~\cite{loshchilov2017sgdr} that decreases the learning rate from $10^{-4}$ to $10^{-6}$, while all remaining settings are unchanged from the first set of experiments.
Each model is trained with $20$ different random seeds for weight initialization, shared across AE, VAE, and $\beta$-VAE.
For the description of individual observations, the centroids are computed on the official training split of \textsc{CelebA}, and the description is applied to observations of the test split.

\section{Results}
\label{sec:results}
This section reports the results of the two sets of experiments described in Section~\ref{sec:experimental_setup}.
Section~\ref{subsec:results_comparison_label_based} compares the proposed scores with the label-based ones on \textsc{3DShapes}, \textsc{dSprites}, and \textsc{MPI3D-Real}, and concludes with a qualitative analysis of the concept-dependence matrices on \textsc{3DShapes}.
Section~\ref{subsec:results_interpret_celeba} reports the results on \textsc{CelebA}, assessing whether the proposed scores reflect the expected ordering among models in the absence of annotations, showing how the concept-dependence and factor-dependence matrices can be used to interpret the learned latent spaces, and illustrating the concept-based description of individual observations.

\subsection{Results on annotated benchmark datasets}
\label{subsec:results_comparison_label_based}
This subsection compares the scores computed through CANDID with the label-based ones on \textsc{3DShapes}, \textsc{dSprites}, and \textsc{MPI3D-Real}.
Since the proposed scores are computed over concepts rather than ground-truth factors, their absolute values are not directly comparable with label-based scores, and the analysis focuses on the induced ordering.

For each dataset, we first report the mean and standard deviation of all scores across the $20$ seeds, assessing whether the expected ordering among models is preserved.
We then examine the agreement between proposed and label-based scores at the level of individual seeds through scatter plots.
This agreement is quantified, for both $\mathbf{M}$ and $\mathbf{M}^{\mathcal{F}}$, through the Spearman rank correlation coefficient~\cite{hastie2009elements}, where a positive value indicates that the two scores tend to increase and decrease together.
Finally, a qualitative analysis on \textsc{3DShapes} relates $\mathbf{M}$ and $\mathbf{M}^{\mathcal{F}}$ to the latent traversals of the models.

\subsubsection{3DShapes.}
\label{subsubsec:results_3dshapes}
Table~\ref{tab:labelfree_3dshapes_multiseed} reports the mean and standard deviation of the scores obtained on \textsc{3DShapes} across the $20$ seeds, computed on both $\mathbf{M}$ and $\mathbf{M}^{\mathcal{F}}$, alongside the label-based ones.

\begin{table}[h!]
\centering
\caption{Disentanglement scores computed through CANDID on \textsc{3DShapes}, averaged over 20 random seeds. Standard deviations are reported in parentheses. Label-based scores are reported for reference. For each configuration and metric, \underline{underline} denotes the best-ranked model, \textit{italic} the second-best, and plain text the third-ranked.}
\label{tab:labelfree_3dshapes_multiseed}
\resizebox{\textwidth}{!}{%
\begin{tabular}{lcccccccccc}
\toprule
& \multicolumn{3}{c}{\textbf{DCI-D} $\uparrow$}
& \multicolumn{3}{c}{\textbf{DCI-C} $\uparrow$}
& \multicolumn{3}{c}{\textbf{MIG} $\uparrow$} \\
\cmidrule(lr){2-4}\cmidrule(lr){5-7}\cmidrule(lr){8-10}
\textbf{Configuration} & AdaGVAE & VAE & AE & AdaGVAE & VAE & AE & AdaGVAE & VAE & AE \\
\midrule
Label-based
    & \underline{0.74 (0.09)} & \textit{0.54 (0.12)} & 0.29 (0.05)
    & \underline{0.63 (0.10)} & \textit{0.47 (0.12)} & 0.09 (0.03)
    & \underline{0.85 (0.12)} & \textit{0.43 (0.17)} & 0.06 (0.02) \\
\midrule
$\mathbf{M}$ (ours)
    & \underline{0.12 (0.01)} & \textit{0.10 (0.02)} & 0.09 (0.01)
    & \underline{0.34 (0.05)} & \textit{0.22 (0.06)} & 0.13 (0.02)
    & \underline{0.14 (0.04)} & \textit{0.08 (0.03)} & 0.02 (0.01) \\
$\mathbf{M}^\mathcal{F}$ (ours)
    & \underline{0.22 (0.02)} & \textit{0.17 (0.03)} & 0.09 (0.02)
    & \underline{0.33 (0.05)} & \textit{0.19 (0.05)} & 0.09 (0.02)
    & \underline{0.14 (0.06)} & \textit{0.07 (0.03)} & 0.02 (0.01) \\
\bottomrule
\end{tabular}%
}
\end{table}

The label-based scores consistently rank AdaGVAE first, VAE second, and AE third across all metrics, in agreement with the expected ordering.
Using only $\mathbf{M}$, this ordering is preserved for all metrics.
For DCI-D, however, VAE and AE differ by only $0.01$, within their standard deviations, so these two models are only weakly separated.
Using $\mathbf{M}^{\mathcal{F}}$, the expected ordering is likewise preserved for all metrics, with a markedly wider separation between models for DCI-D than with $\mathbf{M}$.

\begin{figure}[h!]
    \centering
    \includegraphics[width=0.9\linewidth]{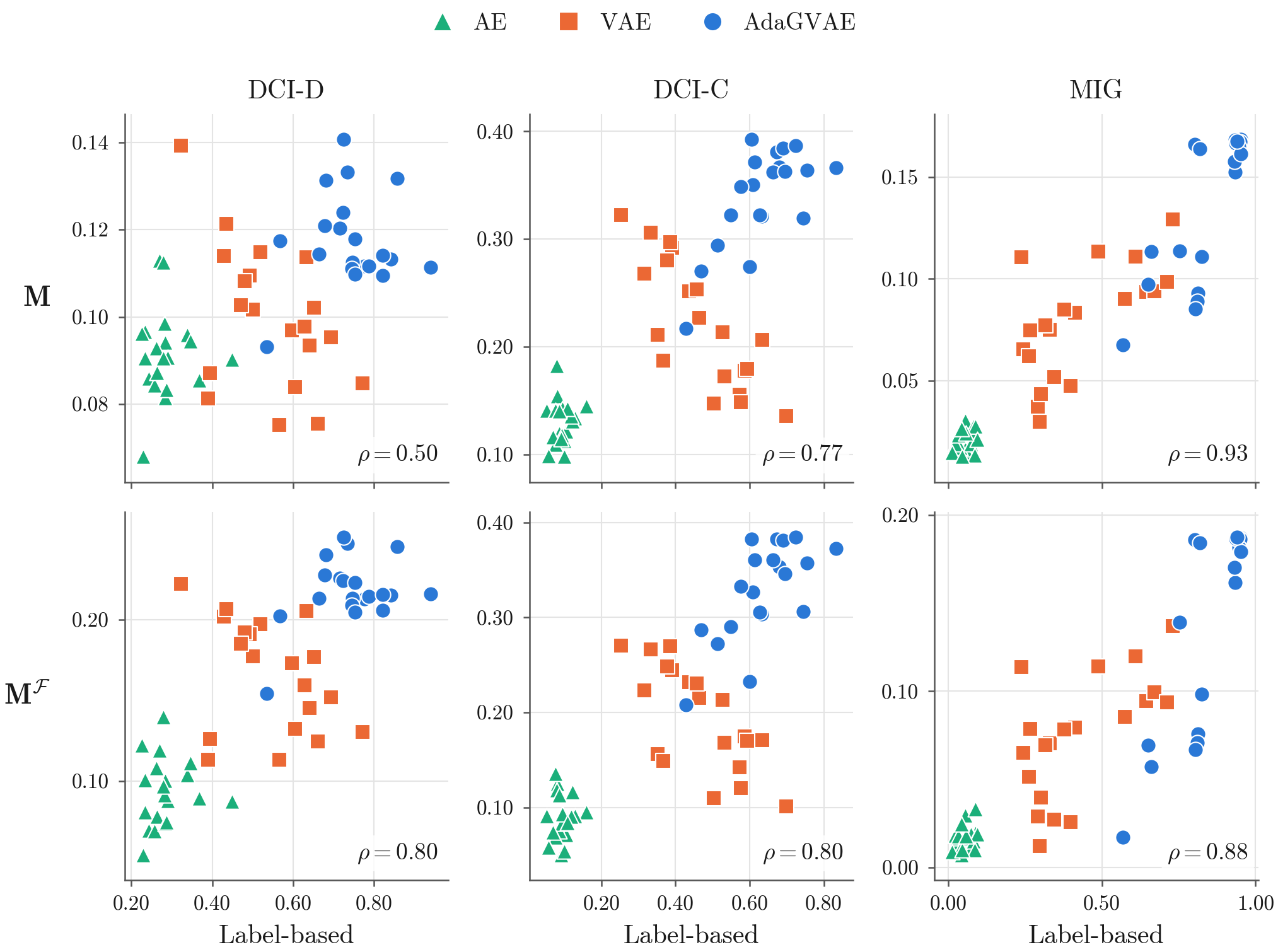}
    \vspace{1em}

    \centering
    \setlength{\tabcolsep}{3pt}
    \begin{tabular}{lccc}
        \toprule
        \textbf{Configuration} & \textbf{DCI-D} $\uparrow$ & \textbf{DCI-C} $\uparrow$ & \textbf{MIG} $\uparrow$ \\
        \midrule
        $\mathbf{M}$ (ours)             & 0.50 & 0.77 & 0.93 \\
        $\mathbf{M}^\mathcal{F}$ (ours) & 0.80 & 0.80 & 0.88 \\
        \bottomrule
    \end{tabular}
    \caption{Label-based vs.\ CANDID DCI-D, DCI-C, and MIG scores on \textsc{3DShapes}. Each point corresponds to a model trained with a given seed; blue circles denote AdaGVAE, orange squares VAE, and green triangles AE. The table reports the Spearman rank correlation between CANDID and label-based scores.}
    \label{fig:scatter_3dshapes}
\end{figure}

Figure~\ref{fig:scatter_3dshapes} reports the scatter plots and the Spearman rank correlations on \textsc{3DShapes}.
In almost all cases, the points are arranged along an increasing trend, with the AdaGVAE models in the upper-right region, the VAE models in the central one, and the AE models in the lower-left one, so that the ordering among models is preserved.
Using only $\mathbf{M}$, the separation is weaker for DCI-D, where the AE and VAE models substantially overlap, reflecting their comparable mean scores in Table~\ref{tab:labelfree_3dshapes_multiseed}.
Accordingly, its correlation is only moderately positive ($\rho = 0.50$), compared to the strongly positive ones of DCI-C and MIG ($\rho = 0.77$ and $\rho = 0.93$).
Using $\mathbf{M}^{\mathcal{F}}$, the three models occupy more distinct regions for DCI-D, reflecting the wider separation between their mean scores, and its correlation becomes strongly positive ($\rho = 0.80$).
For DCI-C and MIG, instead, the arrangement of the points is largely unchanged with respect to $\mathbf{M}$, and their correlations remain strongly positive, slightly increasing for DCI-C ($\rho = 0.80$) and slightly decreasing for MIG ($\rho = 0.88$).
Overall, with $\mathbf{M}^{\mathcal{F}}$ all metrics reach comparable, strongly positive correlations.
This suggests that the weaker result of DCI-D with $\mathbf{M}$ may be due to the dependence on each factor being spread across its concepts, rather than to an intrinsic limitation of the metric.
The highest agreement is nonetheless achieved by MIG with $\mathbf{M}$ ($\rho = 0.93$).

On \textsc{3DShapes}, these results show that the proposed scores are positively correlated with the label-based ones across models and seeds and preserve the expected ordering among models, with $\mathbf{M}^{\mathcal{F}}$ yielding more consistent agreement across metrics than $\mathbf{M}$.

\subsubsection{DSprites.}
\label{subsubsec:results_dsprites}
The concept vocabulary for \textsc{dSprites} is reported in Table~\ref{tab:vocab_dsprites} (Appendix~\ref{app:vocabularies}).
Table~\ref{tab:labelfree_dsprites_multiseed} reports the scores obtained on \textsc{dSprites}, organized as in Table~\ref{tab:labelfree_3dshapes_multiseed}.

\begin{table}[h!]
\centering
\caption{Disentanglement scores computed through CANDID on \textsc{dSprites}, averaged over 20 random seeds. Standard deviations are reported in parentheses. Label-based scores are reported for reference. For each configuration and metric, \underline{underline} denotes the best-ranked model, \textit{italic} the second-best, and plain text the third-ranked.}
\label{tab:labelfree_dsprites_multiseed}
\resizebox{\textwidth}{!}{%
\begin{tabular}{lcccccccccc}
\toprule
& \multicolumn{3}{c}{\textbf{DCI-D} $\uparrow$}
& \multicolumn{3}{c}{\textbf{DCI-C} $\uparrow$}
& \multicolumn{3}{c}{\textbf{MIG} $\uparrow$} \\
\cmidrule(lr){2-4}\cmidrule(lr){5-7}\cmidrule(lr){8-10}
\textbf{Configuration} & AdaGVAE & VAE & AE & AdaGVAE & VAE & AE & AdaGVAE & VAE & AE \\
\midrule
Label-based
    & \underline{0.69 (0.13)} & \textit{0.42 (0.12)} & 0.28 (0.05)
    & \underline{0.56 (0.13)} & \textit{0.24 (0.08)} & 0.16 (0.04)
    & \underline{0.39 (0.02)} & \textit{0.09 (0.05)} & 0.03 (0.02) \\
\midrule
$\mathbf{M}$ (ours)
    & \textit{0.10 (0.01)} & \underline{0.10 (0.01)} & 0.10 (0.01)
    & \underline{0.18 (0.02)} & \textit{0.16 (0.03)} & 0.10 (0.02)
    & \underline{0.05 (0.02)} & \textit{0.04 (0.02)} & 0.01 (0.01) \\
$\mathbf{M}^\mathcal{F}$ (ours)
    & \underline{0.11 (0.01)} & \textit{0.08 (0.02)} & 0.05 (0.01)
    & \underline{0.14 (0.03)} & \textit{0.11 (0.03)} & 0.07 (0.02)
    & \underline{0.04 (0.02)} & \textit{0.03 (0.02)} & 0.01 (0.01) \\
\bottomrule
\end{tabular}%
}
\end{table}

As for \textsc{3DShapes}, the label-based scores consistently rank AdaGVAE first, VAE second, and AE third across all metrics.
Using only $\mathbf{M}$, this ordering is preserved for DCI-C and MIG, although AdaGVAE and VAE differ by amounts comparable to their standard deviations. 
For DCI-D, instead, the three models obtain practically equivalent mean scores, which coincide at the reported precision, with VAE ranked marginally first.
Using $\mathbf{M}^{\mathcal{F}}$, the expected ordering is recovered for all metrics, with differences between models larger than the standard deviations for DCI-D, and comparable to them for DCI-C and MIG.

\begin{figure}[h!]
    \centering
    \includegraphics[width=0.9\linewidth]{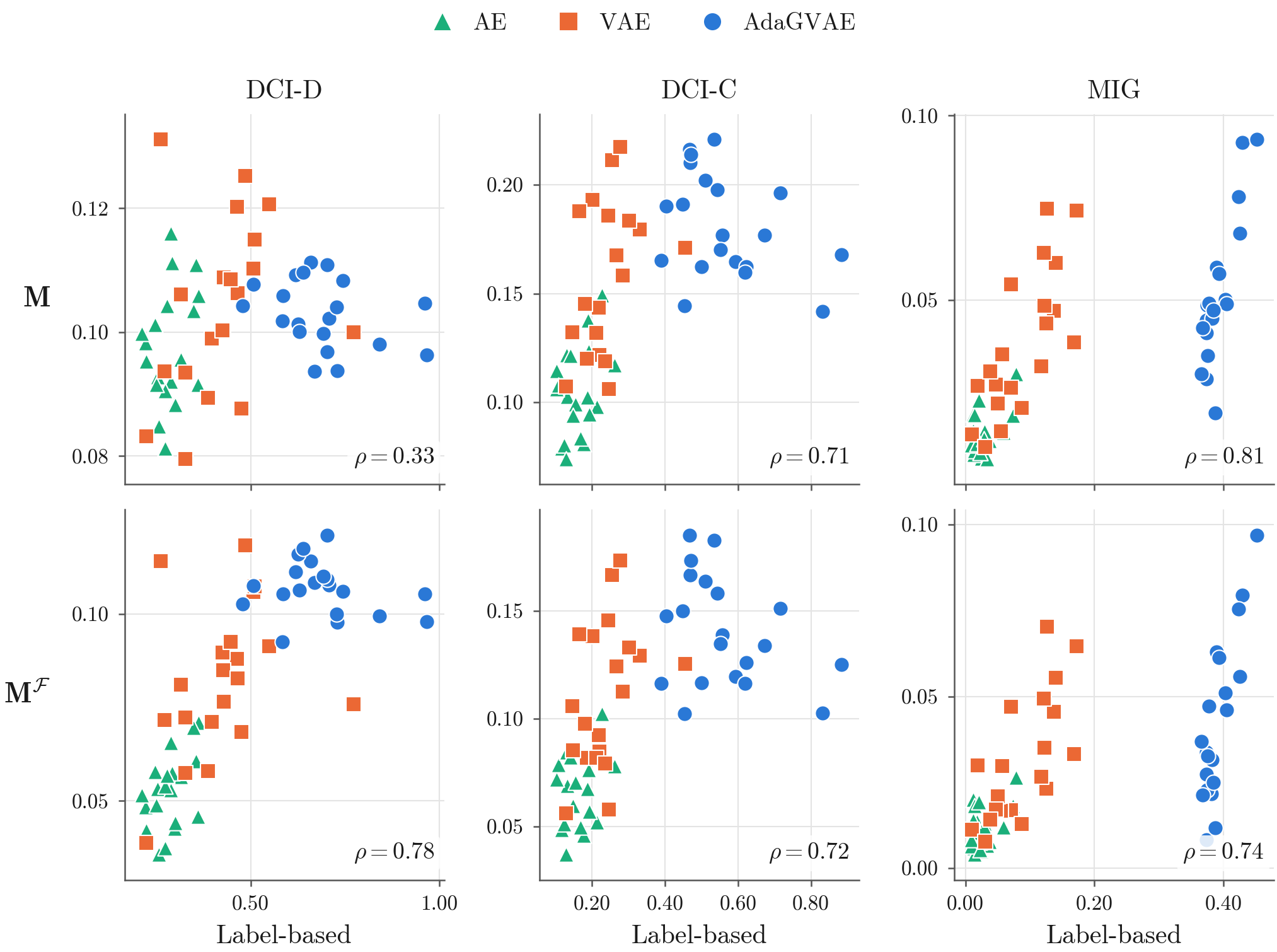}
    \vspace{1em}

    \centering
    \setlength{\tabcolsep}{3pt}
    \begin{tabular}{lccc}
        \toprule
        \textbf{Configuration} & \textbf{DCI-D} $\uparrow$ & \textbf{DCI-C} $\uparrow$ & \textbf{MIG} $\uparrow$ \\
        \midrule
        $\mathbf{M}$ (ours)             & 0.33 & 0.71 & 0.81 \\
        $\mathbf{M}^\mathcal{F}$ (ours) & 0.78 & 0.72 & 0.74 \\
        \bottomrule
    \end{tabular}
    \caption{Label-based vs.\ CANDID DCI-D, DCI-C, and MIG scores on \textsc{dSprites}. Each point corresponds to a model trained with a given seed; blue circles denote AdaGVAE, orange squares VAE, and green triangles AE. The table reports the Spearman rank correlation between CANDID and label-based scores.}
    \label{fig:scatter_dsprites}
\end{figure}

Figure~\ref{fig:scatter_dsprites} reports the scatter plots and the Spearman rank correlations on \textsc{dSprites}.
For DCI-C and MIG, the points are arranged along an increasing trend, with the AE models in the lower-left region and the AdaGVAE models in the right one, although the VAE models largely overlap with the AdaGVAE ones along the vertical axis.
Using only $\mathbf{M}$, DCI-D exhibits only a weak trend, with the VAE models overlapping with both the AE and the AdaGVAE ones.
Accordingly, its correlation is only weakly positive ($\rho = 0.33$), compared to the strongly positive ones of DCI-C and MIG ($\rho = 0.71$ and $\rho = 0.81$).
Using $\mathbf{M}^{\mathcal{F}}$, the increasing trend becomes clear also for DCI-D, with the three models occupying more distinct regions, and its correlation becomes strongly positive ($\rho = 0.78$).
For DCI-C and MIG, instead, the arrangement of the points is largely unchanged with respect to $\mathbf{M}$, with the correlation slightly increasing for DCI-C ($\rho = 0.72$) and decreasing for MIG ($\rho = 0.74$).
Overall, with $\mathbf{M}^{\mathcal{F}}$ all metrics reach comparable, strongly positive correlations.
This is in line with the behavior observed on \textsc{3DShapes}, and supports the interpretation that the weak result of DCI-D with $\mathbf{M}$ is due to the dependence on each factor being spread across its concepts.

On \textsc{dSprites}, these results show that the proposed scores are positively correlated with the label-based ones across models and seeds.
With $\mathbf{M}^{\mathcal{F}}$, they preserve the expected ordering among models for all metrics and yield more consistent agreement across metrics than $\mathbf{M}$, although with a weaker separation between AdaGVAE and VAE than on \textsc{3DShapes}.

\subsubsection{MPI3D-Real.}
\label{subsubsec:results_mpi3dreal}
The concept vocabulary for \textsc{MPI3D-Real} is reported in Table~\ref{tab:vocab_mpi3dreal} (Appendix~\ref{app:vocabularies}).
Table~\ref{tab:labelfree_mpi3dreal_multiseed} reports the scores obtained on \textsc{MPI3D-Real}, organized as in Tables~\ref{tab:labelfree_3dshapes_multiseed} and~\ref{tab:labelfree_dsprites_multiseed}.

\begin{table}[h!]
\centering
\caption{Disentanglement scores computed through CANDID on \textsc{MPI3D-Real}, averaged over 20 random seeds. Standard deviations are reported in parentheses. Label-based scores are reported for reference. For each configuration and metric, \underline{underline} denotes the best-ranked model, \textit{italic} the second-best, and plain text the third-ranked.}
\label{tab:labelfree_mpi3dreal_multiseed}
\resizebox{\textwidth}{!}{%
\begin{tabular}{lcccccccccc}
\toprule
& \multicolumn{3}{c}{\textbf{DCI-D} $\uparrow$}
& \multicolumn{3}{c}{\textbf{DCI-C} $\uparrow$}
& \multicolumn{3}{c}{\textbf{MIG} $\uparrow$} \\
\cmidrule(lr){2-4}\cmidrule(lr){5-7}\cmidrule(lr){8-10}
\textbf{Configuration} & AdaGVAE & VAE & AE & AdaGVAE & VAE & AE & AdaGVAE & VAE & AE \\
\midrule
Label-based
    & \underline{0.69 (0.12)} & \textit{0.56 (0.11)} & 0.32 (0.05)
    & \underline{0.51 (0.12)} & \textit{0.35 (0.13)} & 0.11 (0.02)
    & \underline{0.27 (0.09)} & \textit{0.13 (0.10)} & 0.03 (0.02) \\
\midrule
$\mathbf{M}$ (ours)
    & \underline{0.14 (0.02)} & \textit{0.12 (0.02)} & 0.11 (0.01)
    & \underline{0.28 (0.04)} & \textit{0.24 (0.05)} & 0.11 (0.01)
    & \underline{0.10 (0.02)} & \textit{0.07 (0.02)} & 0.01 ($<$ 0.01) \\
$\mathbf{M}^\mathcal{F}$ (ours)
    & \underline{0.17 (0.05)} & \textit{0.14 (0.03)} & 0.06 (0.01)
    & \underline{0.26 (0.05)} & \textit{0.22 (0.06)} & 0.04 (0.01)
    & \underline{0.11 (0.04)} & \textit{0.07 (0.04)} & 0.01 ($<$ 0.01) \\
\bottomrule
\end{tabular}%
}
\end{table}

As for the previous datasets, the label-based scores consistently rank AdaGVAE first, VAE second, and AE third across all metrics.
Using only $\mathbf{M}$, this ordering is preserved for all metrics.
For DCI-D, however, the mean scores of consecutive models differ by only $0.02$ and $0.01$, which are comparable to their standard deviations, so the three models are only weakly separated.
Using $\mathbf{M}^{\mathcal{F}}$, the expected ordering is likewise preserved for all metrics, with a markedly wider separation of AE from the other two models for DCI-D than with $\mathbf{M}$.

\begin{figure}[h!]
    \centering
    \includegraphics[width=0.9\linewidth]{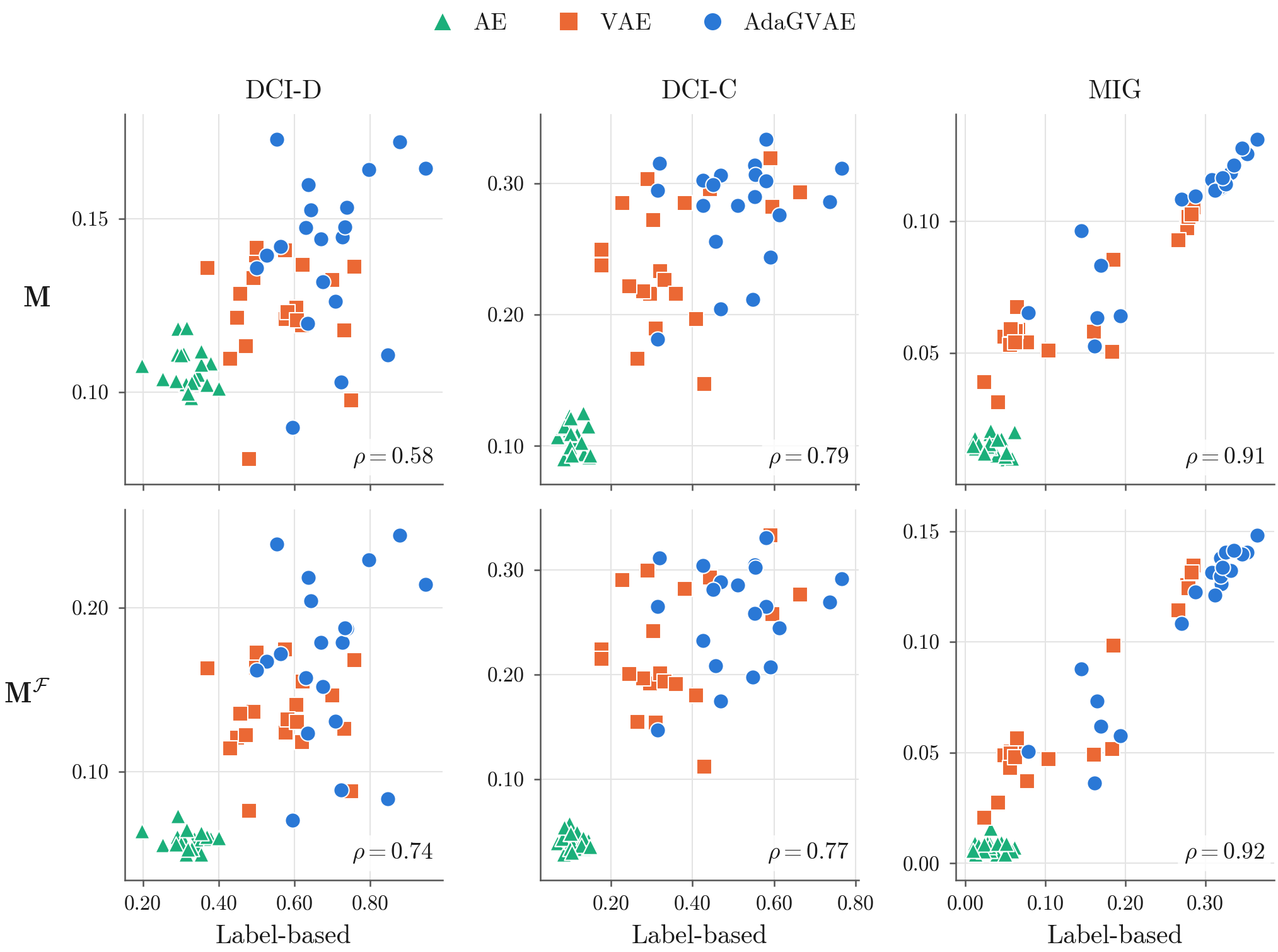}
    \vspace{1em}

    \centering
    \setlength{\tabcolsep}{3pt}
    \begin{tabular}{lccc}
        \toprule
        \textbf{Configuration} & \textbf{DCI-D} $\uparrow$ & \textbf{DCI-C} $\uparrow$ & \textbf{MIG} $\uparrow$ \\
        \midrule
        $\mathbf{M}$ (ours)             & 0.58 & 0.79 & 0.91 \\
        $\mathbf{M}^\mathcal{F}$ (ours) & 0.74 & 0.77 & 0.92 \\
        \bottomrule
    \end{tabular}
    \caption{Label-based vs.\ CANDID DCI-D, DCI-C, and MIG scores on \textsc{MPI3D-Real}. Each point corresponds to a model trained with a given seed; blue circles denote AdaGVAE, orange squares VAE, and green triangles AE. The table reports the Spearman rank correlation between CANDID and label-based scores.}
    \label{fig:scatter_mpi3dreal}
\end{figure}

Figure~\ref{fig:scatter_mpi3dreal} reports the scatter plots and the Spearman rank correlations on \textsc{MPI3D-Real}.
For all metrics, the points are arranged along an increasing trend, with the AE models in the lower-left region, the AdaGVAE models in the upper-right one, and the VAE models spread between them, partially overlapping with the AdaGVAE ones.
Using only $\mathbf{M}$, the separation is weaker for DCI-D, where the VAE models overlap with both the AE and the AdaGVAE ones.
Accordingly, its correlation is only moderately positive ($\rho = 0.58$), compared to the strongly positive ones of DCI-C and MIG ($\rho = 0.79$ and $\rho = 0.91$).
Using $\mathbf{M}^{\mathcal{F}}$, the AE models become clearly separated from the others for DCI-D, and its correlation becomes strongly positive ($\rho = 0.74$).
For DCI-C and MIG, instead, the arrangement of the points is largely unchanged with respect to $\mathbf{M}$, and their correlations remain strongly positive, slightly decreasing for DCI-C ($\rho = 0.77$) and slightly increasing for MIG ($\rho = 0.92$).
Overall, with $\mathbf{M}^{\mathcal{F}}$ all metrics reach strongly positive correlations.
This is in line with the behavior observed on \textsc{3DShapes} and \textsc{dSprites}, and further supports the interpretation that the weaker result of DCI-D with $\mathbf{M}$ is due to the dependence on each factor being spread across its concepts.

On \textsc{MPI3D-Real}, these results show that the proposed scores are positively correlated with the label-based ones across models and seeds, and preserve the expected ordering among models.
As on the other datasets, $\mathbf{M}^{\mathcal{F}}$ yields more consistent agreement across metrics than $\mathbf{M}$, with MIG reaching the strongest agreement.

\subsubsection{Qualitative analysis of the concept-dependence matrices.}
\label{subsubsec:results_3dshapes_qualitative}
We report a qualitative analysis on \textsc{3DShapes} for a single, randomly chosen seed, comparing the latent traversals of the models trained with it with the corresponding matrices $\mathbf{M}$ and $\mathbf{M}^{\mathcal{F}}$.

\begin{figure}[h!]
    \centering
    \scalebox{0.8}{
        \begin{subfigure}[t]{0.55\linewidth}
            \centering
            \includegraphics[width=\linewidth]{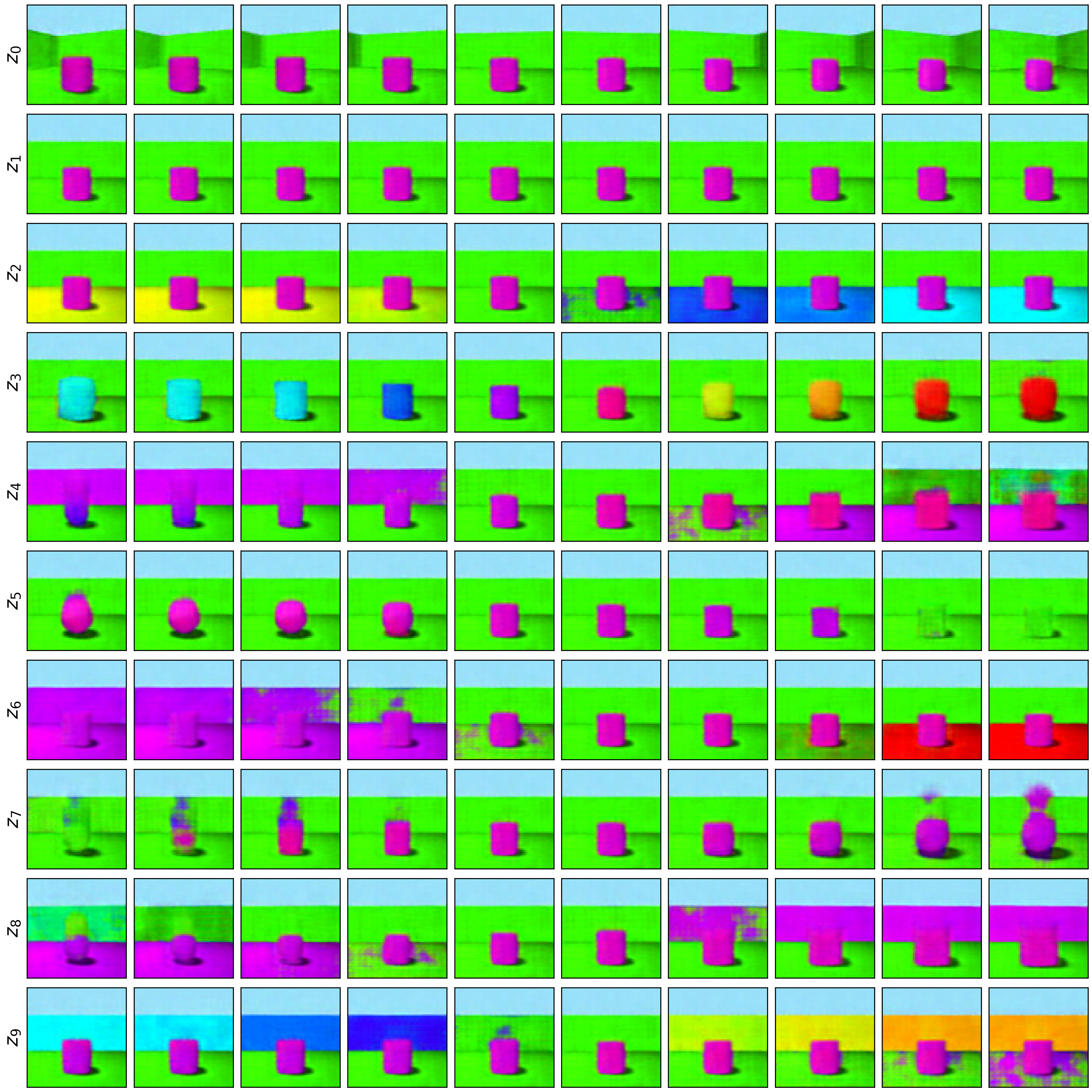}
            \caption{VAE}
            \label{fig:traversals_3dshapes_vae}
        \end{subfigure}
        \hfill
        \begin{subfigure}[t]{0.55\linewidth}
            \centering
            \includegraphics[width=\linewidth]{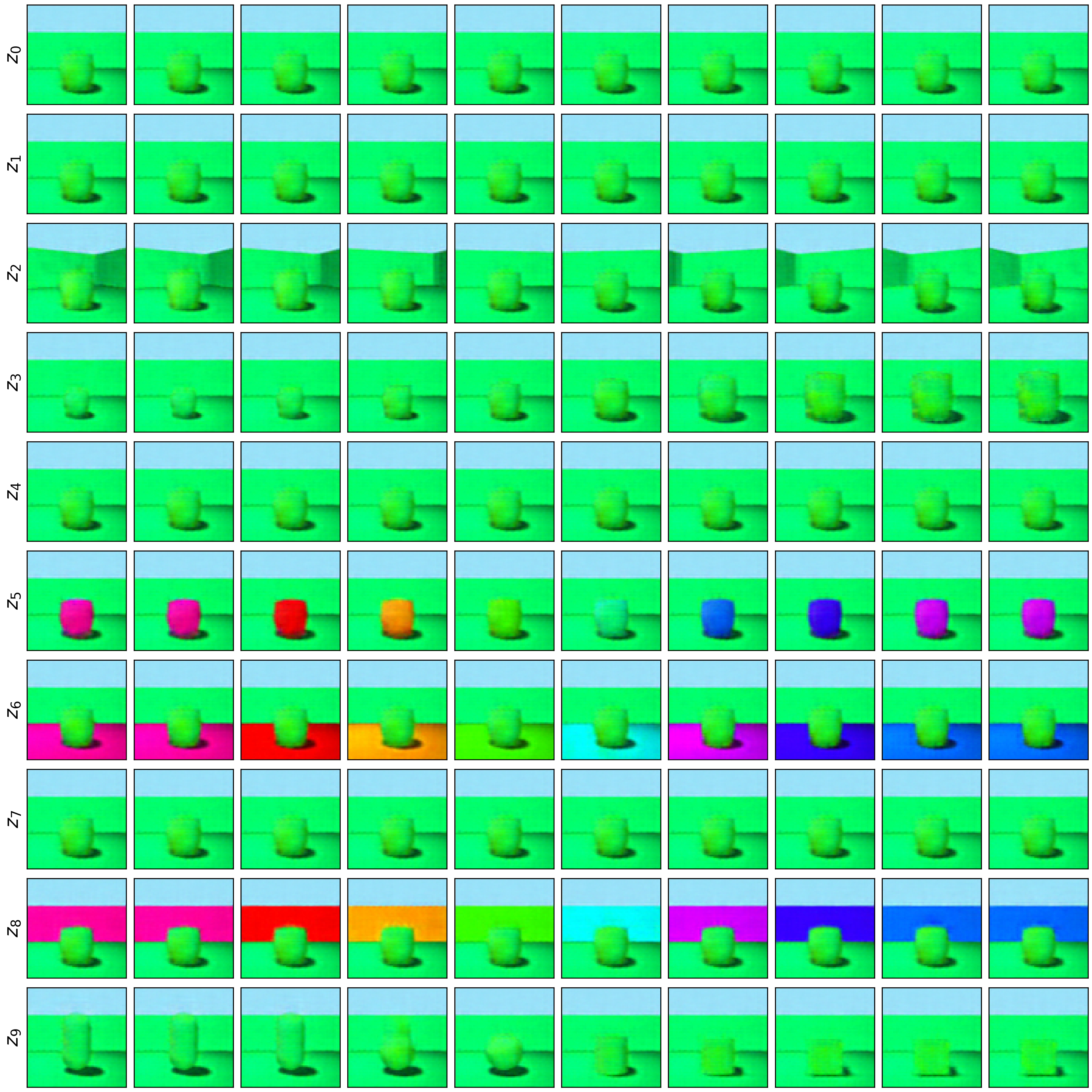}
            \caption{AdaGVAE}
            \label{fig:traversals_3dshapes_adagvae}
        \end{subfigure}
    }
    
    \vspace{1em}
    
    \scalebox{0.9}{
        \begin{subfigure}[t]{\linewidth}
            \centering
            \setlength{\tabcolsep}{4pt}
            \begin{tabular}{lcccccccccc}
                \toprule
                & $z_0$ & $z_1$ & $z_2$ & $z_3$ & $z_4$ & $z_5$ & $z_6$ & $z_7$ & $z_8$ & $z_9$ \\
                \midrule
                VAE     & 0.99 & 0.00 & 1.01 & 1.03 & 1.02 & 0.88 & 1.00 & 0.97 & 1.02 & 0.99 \\
                AdaGVAE & 0.00 & 0.00 & 1.04 & 1.01 & 0.00 & 1.02 & 1.06 & 0.00 & 1.06 & 1.04 \\
                \bottomrule
            \end{tabular}
            \caption{Variance of the posterior mean of each latent dimension.}
            \label{tab:variance_3dshapes}
        \end{subfigure}
    }

    \caption{
    Latent traversals on \textsc{3DShapes} for VAE~(a) and AdaGVAE~(b), and variance of the posterior mean of each latent dimension across the dataset~(c).
    In each row, a single latent dimension is varied over $[-3, 3]$, while the others are fixed to zero, i.e., the mean of the prior.
    Dimensions whose posterior mean has variance $\approx 0$ have collapsed to the prior and carry no information about the input.
    In the AdaGVAE, four dimensions collapse ($z_0$, $z_1$, $z_4$, $z_7$), whereas in the VAE only $z_1$ does.
    }
    \label{fig:traversals_3dshapes}
\end{figure}

Figure~\ref{fig:traversals_3dshapes} shows the latent traversals for the VAE and AdaGVAE.
The AE is not included, as its latent space is not regularized towards a prior, so the traversal range is not defined.
In the AdaGVAE, six dimensions exhibit clear, monosemantic responses, each corresponding to a distinct factor of variation, namely \emph{shape} ($z_9$), \emph{scale} ($z_3$), \emph{orientation} ($z_2$), \emph{wall hue} ($z_8$), \emph{floor hue} ($z_6$), and \emph{object hue} ($z_5$).
The remaining four dimensions produce no perceptible variation and have a posterior mean with near-zero variance (Figure~\ref{tab:variance_3dshapes}), indicating that they have collapsed, i.e., their approximate posterior matches the prior and carries no information about the input~\cite{burda2015importance,he2019lagging}.
In contrast, the VAE yields a substantially more entangled representation, in which \emph{shape} is distributed across $z_3$, $z_4$, $z_5$, $z_7$, and $z_8$; \emph{floor hue} across $z_2$, $z_4$, $z_6$, $z_8$, and $z_9$; \emph{wall hue} across $z_4$, $z_6$, $z_8$, and $z_9$; and \emph{object hue} across $z_3$, $z_4$, $z_5$, and $z_7$.
In this case, only $z_1$ collapses, while the remaining dimensions retain variance close to one.

% \input{tables/3dshapes_dcimig_oneseed}

% Table~\ref{tab:scores_3dshapes} reports the label-based scores of the three models for the selected seed.
% The AdaGVAE achieves substantially higher scores across all metrics, i.e., $0.94$ for DCI-D, $0.83$ for DCI-C, and $0.93$ for MIG, confirming that its weakly supervised training objective effectively promotes disentanglement, consistently with the monosemantic dimensions observed in the traversals.
% The VAE yields considerably lower scores, i.e., $0.39$, $0.35$, and $0.40$, consistently with the entangled structure observed in the traversals.
% The AE, lacking both a variational objective and disentanglement pressure, obtains the lowest scores, i.e., $0.29$, $0.09$, and $0.07$.
% This ordering serves as the reference for the analysis of the proposed scores on this seed, presented in the following.

\begin{figure}[h!]
    \centering
    \includegraphics[width=\linewidth]{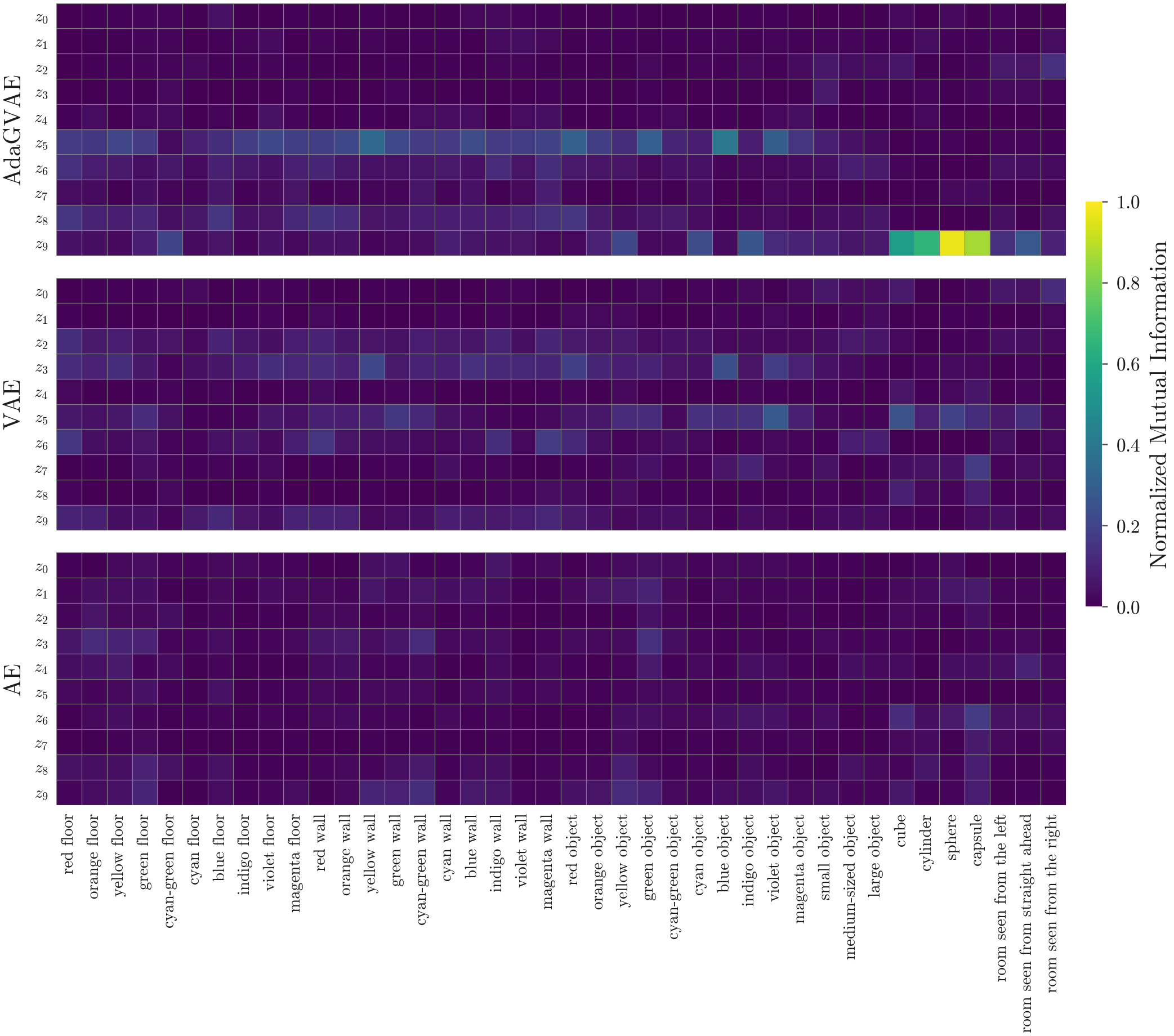}
    \caption{Concept-dependence matrices $\mathbf{M}$ on \textsc{3DShapes} for AdaGVAE, VAE, and AE, for the selected seed. Rows correspond to the latent dimensions and columns to the concepts of the vocabulary in Table~\ref{tab:vocab_3dshapes}, ordered by factor. Each entry $M_{jk}$ is the MI between $z_j$ and $v_k$, normalized by the entropy of $v_k$.}
    \label{fig:M_3dshapes}
\end{figure}

\begin{figure}[h!]
    \centering
    \includegraphics[width=0.8\linewidth]{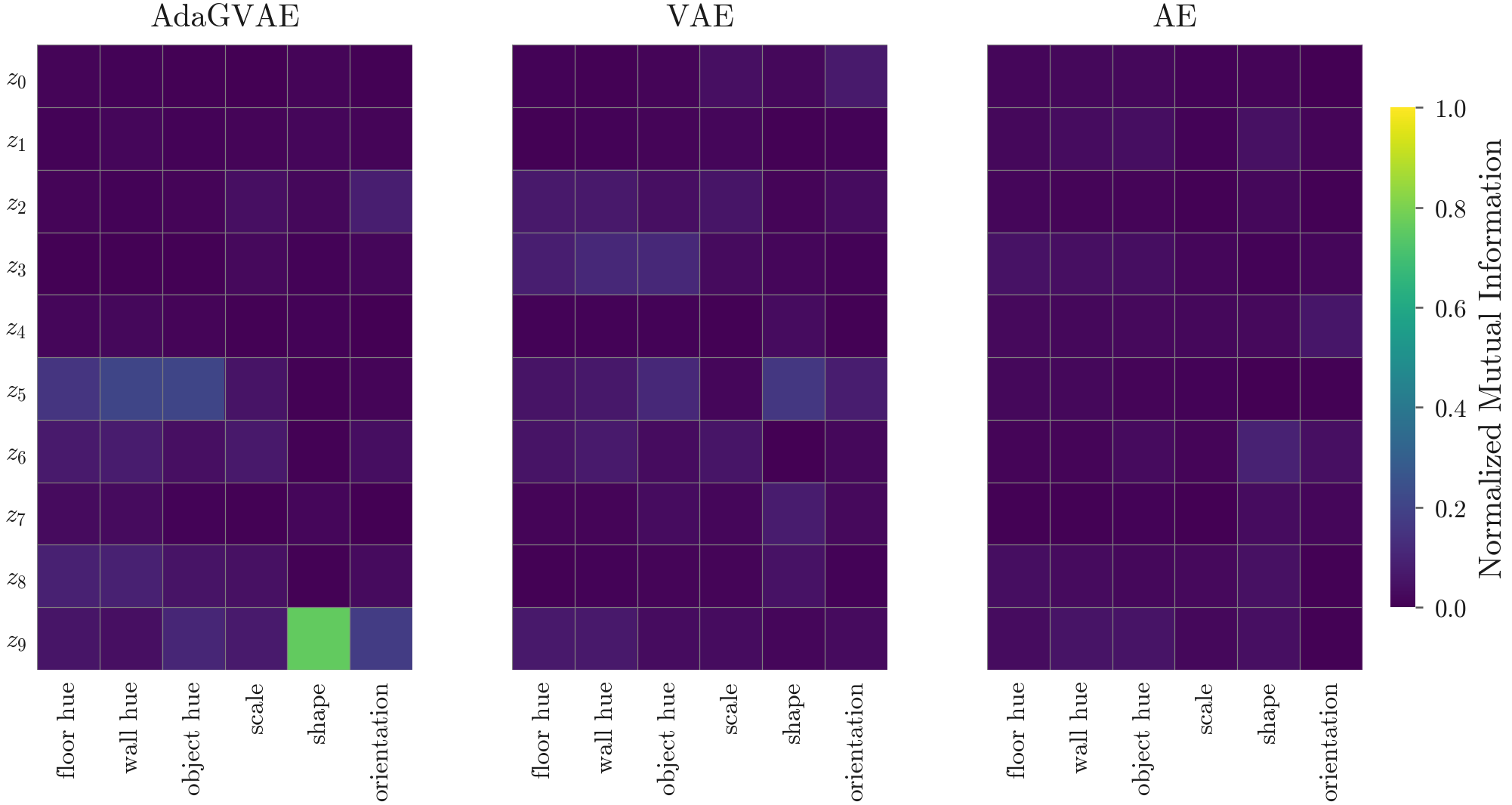}
    \caption{Factor-dependence matrices $\mathbf{M}^{\mathcal{F}}$ on \textsc{3DShapes} for AdaGVAE, VAE, and AE, for the selected seed. Rows correspond to the latent dimensions and columns to the factors of Table~\ref{tab:vocab_3dshapes}. Each entry is obtained by pooling the entries of $\mathbf{M}$ over the concepts of the corresponding factor, as in Eq.~\eqref{eq:group}.}
    \label{fig:MF_3dshapes}
\end{figure}

We next examine the matrices $\mathbf{M}$ and $\mathbf{M}^{\mathcal{F}}$ obtained for the same seed with the vocabulary of Table~\ref{tab:vocab_3dshapes}, reported in Figures~\ref{fig:M_3dshapes} and~\ref{fig:MF_3dshapes}, respectively.

Figure~\ref{fig:M_3dshapes} reports the concept-dependence matrices $\mathbf{M}$ of the three models.
In the AdaGVAE, the dependence is concentrated on a few latent dimensions, whose responses are in line with the traversals in Figure~\ref{fig:traversals_3dshapes}.
The strongest dependence in the whole matrix is exhibited by $z_9$, concentrated on the four \emph{shape} concepts, with values close to $1$ for \emph{sphere} and \emph{capsule} and lower values for \emph{cube} and \emph{cylinder}, together with moderate responses on a few color and orientation concepts.
Orientation concepts depend on both $z_2$, which encodes \emph{orientation} in the traversals, and $z_9$, the latter exhibiting the stronger dependence.
Color concepts depend mainly on $z_5$, $z_6$, and $z_8$, which encode the three hue factors in the traversals, while the remaining dimensions show little dependence on them.
Among these, $z_5$ exhibits a stronger dependence on object colors, whereas $z_6$ and $z_8$ respond more weakly, without a clear separation between floor and wall colors.
In contrast, scale concepts show only a weak dependence on $z_3$, which encodes \emph{scale} in the traversals, making it the least recoverable factor.
This is possibly because size is a relative property, hard to assess from a single image without a reference for comparison.
The remaining dimensions, namely $z_0$, $z_1$, $z_4$, and $z_7$, show near-zero dependence on all concepts, consistently with their collapse to the prior.

In the VAE, the dependence between latent dimensions and concepts is more diffuse and of lower intensity, in line with the entangled structure observed in the traversals.
For instance, color concepts depend on several dimensions, such as $z_2$, $z_3$, $z_5$, and $z_6$, and shape concepts on both $z_5$ and $z_7$, while the collapsed $z_1$ shows near-zero dependence on all concepts.
In the AE, the dependence is generally low across all dimensions and concepts, with only weak associations, such as $z_6$ with some shape concepts, as expected in the absence of any disentanglement pressure.

Figure~\ref{fig:MF_3dshapes} reports the corresponding matrices $\mathbf{M}^{\mathcal{F}}$, where the concepts are pooled into the six factors of Table~\ref{tab:vocab_3dshapes}.
In the AdaGVAE, the strongest dependence is exhibited by $z_9$, concentrated on \emph{shape}, with a weaker response on \emph{orientation}.
The three hue factors depend mainly on $z_5$, to a comparable extent, whereas $z_6$ and $z_8$ show a weaker dependence on \emph{floor hue} and \emph{wall hue}, reflecting at the factor level the behavior of the color concepts observed on $\mathbf{M}$.
\emph{Orientation} also depends on $z_2$, consistently with its role in the traversals, whereas no dimension exhibits a clear dependence on \emph{scale}, and the collapsed dimensions show near-zero dependence on all factors.

In the VAE, the dependence remains diffuse and of low intensity, with the hue factors spread across $z_3$ and $z_5$, and \emph{shape} across $z_5$ and $z_7$.
In the AE, all dependences remain weak, the most visible being that of $z_6$ on \emph{shape}.

Compared to $\mathbf{M}$, pooling the concepts of each factor concentrates the dependence of the dimensions encoding that factor on a single entry, as for $z_9$ on \emph{shape} in the AdaGVAE.
Since DCI-D penalizes dimensions whose dependence is spread across several entries, a dimension encoding a single factor is penalized on $\mathbf{M}$ but no longer on $\mathbf{M}^{\mathcal{F}}$, which explains the clearer separation between models obtained by DCI-D on $\mathbf{M}^{\mathcal{F}}$.

Overall, the dimensions encoding factors related to the foreground object, i.e., \emph{shape} and \emph{object hue}, exhibit a stronger dependence on the corresponding concepts than those encoding factors related to background elements, i.e., \emph{floor hue} and \emph{wall hue}.
This is consistent with the documented tendency of CLIP to assign greater weight to foreground objects than to background elements~\cite{chew2026clip,li2025unbiased}, which may make the colors of the floor and walls harder to capture than that of the object.
\emph{Scale}, instead, remains the least recoverable factor despite being related to the object, possibly due to the relative nature of size discussed above.

% Table~\ref{tab:labelfree_3dshapes} reports the label-free disentanglement scores.
% The proposed method correctly recovers the ranking among the three models established by the supervised metrics, with the AdaGVAE outperforming the VAE, which in turn outperforms the AE.

% \input{tables/results_3dshapes_oneconfig}

% Table~\ref{tab:labelfree_3dshapes} reports the proposed scores for the selected seed, alongside the label-based ones.
% Using $\mathbf{M}$, the ordering established by the label-based scores is recovered for DCI-C and MIG, while for DCI-D the AE is ranked above the VAE, although by only $0.01$, in line with the weak separation between these two models observed across seeds in Table~\ref{tab:labelfree_3dshapes_multiseed}.
% Using $\mathbf{M}^{\mathcal{F}}$, the ordering is recovered for all metrics, with the AdaGVAE clearly separated from the other two models, consistently with the concentration of the dependence observed in Figure~\ref{fig:MF_3dshapes}.

% Overall, beyond reproducing the expected ordering, the proposed framework associates each latent dimension with concepts and factors that closely match the behavior observed in the latent traversals, providing a concept-grounded interpretation of the latent space without any instance-level annotation.

\subsection{Results on \textsc{CelebA} without annotations}
\label{subsec:results_interpret_celeba}
This subsection reports the results on \textsc{CelebA}, whose concept vocabulary is given in Table~\ref{tab:vocab_celeba} (Appendix~\ref{app:vocabularies}).
We first report the scores computed through CANDID on both $\mathbf{M}$ and $\mathbf{M}^{\mathcal{F}}$, assessing whether the expected ordering among models is preserved in the absence of annotations.
We then examine the factor-dependence matrix of the $\beta$-VAE, showing how it can be used to interpret the learned latent space.
Finally, we illustrate the concept-based description of individual observations.

\begin{table}[h!]
\centering
\caption{Disentanglement scores computed through CANDID on \textsc{CelebA}, averaged over 20 random seeds. Standard deviations are reported in parentheses. The $\beta$-VAE uses $\beta{=}5$. Label-based scores are not reported, since the attribute annotations of \textsc{CelebA} are disregarded. For each configuration and metric, \underline{underline} denotes the best-ranked model, \textit{italic} the second-best, and plain text the third-ranked.}
\label{tab:results_celeba_metrics}
\resizebox{\textwidth}{!}{%
\begin{tabular}{lccccccccc}
\toprule
& \multicolumn{3}{c}{\textbf{DCI-D} $\uparrow$}
& \multicolumn{3}{c}{\textbf{DCI-C} $\uparrow$}
& \multicolumn{3}{c}{\textbf{MIG} $\uparrow$} \\
\cmidrule(lr){2-4}\cmidrule(lr){5-7}\cmidrule(lr){8-10}
\textbf{Configuration} & $\beta$-VAE & VAE & AE & $\beta$-VAE & VAE & AE & $\beta$-VAE & VAE & AE \\
\midrule
$\mathbf{M}$ (ours)
    & \textit{0.15 (0.01)} & \underline{0.15 (0.01)} & 0.14 (0.01)
    & \underline{0.27 (0.03)} & \textit{0.22 (0.03)} & 0.17 (0.03)
    & \underline{0.02 ($<$ 0.01)} & \textit{0.01 ($<$ 0.01)} & 0.01 ($<$ 0.01) \\
$\mathbf{M}^\mathcal{F}$ (ours)
    & \textit{0.14 (0.01)} & \underline{0.15 (0.01)} & 0.13 (0.01)
    & \underline{0.22 (0.03)} & \textit{0.17 (0.03)} & 0.13 (0.03)
    & \underline{0.02 ($<$ 0.01)} & \textit{0.01 ($<$ 0.01)} & 0.01 ($<$ 0.01) \\
\bottomrule
\end{tabular}%
}
\end{table}

Table~\ref{tab:results_celeba_metrics} reports the mean and standard deviation of the scores obtained on \textsc{CelebA} across the $20$ seeds, computed on both $\mathbf{M}$ and $\mathbf{M}^{\mathcal{F}}$.
Using only $\mathbf{M}$, the expected ordering is preserved for DCI-C and MIG.
For DCI-C, consecutive models differ by $0.05$, which is larger than their standard deviations, so the three models are well separated.
For MIG, the scores of all models are close to zero, not exceeding $0.02$, with the VAE and the AE coinciding at the reported precision.
For DCI-D, instead, the three models obtain practically equivalent mean scores, differing by at most $0.01$, within their standard deviations, with the VAE ranked marginally first and the $\beta$-VAE second.
Using $\mathbf{M}^{\mathcal{F}}$, the same pattern is observed for DCI-C and MIG.
The expected ordering is preserved, consecutive models differ by $0.05$ and $0.04$ for DCI-C, and the MIG scores coincide with those obtained with $\mathbf{M}$ at the reported precision.
For DCI-D, the VAE remains ranked first, but the AE is more clearly separated from it than with $\mathbf{M}$, with a difference of $0.02$, larger than their standard deviations, whereas the VAE and the $\beta$-VAE differ by only $0.01$, within their standard deviations.

On \textsc{CelebA}, these results show that, in the absence of annotations, the proposed scores are largely consistent with the ordering expected from the objectives of the models.
DCI-C clearly separates all three models, and MIG preserves their ordering, although with scores close to zero.
DCI-D, instead, does not distinguish the VAE from the $\beta$-VAE, while still ranking the AE last.
Since no label-based reference is available in this setting, this agreement with the expected ordering does not constitute a validation on its own, but provides further evidence complementing that obtained on the annotated benchmarks.

\begin{figure}[t]
    \centering
    \begin{subfigure}[b]{0.52\linewidth}
        \centering
        \includegraphics[width=\linewidth]{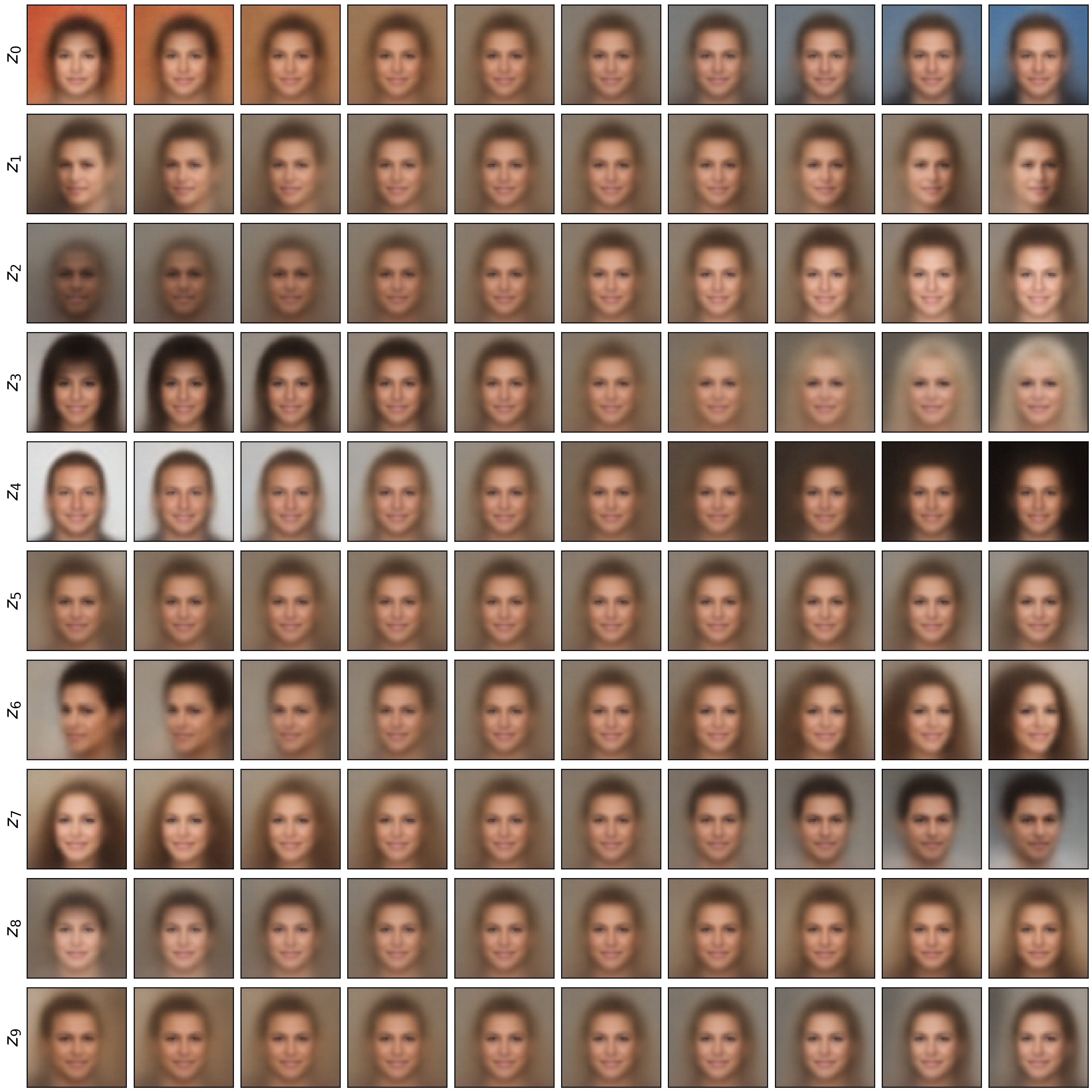}
        \caption{Latent traversals}
        \label{fig:celeba_traversals}
    \end{subfigure}
    \hfill
    \begin{subfigure}[b]{0.44\linewidth}
        \centering
        \includegraphics[width=\linewidth]{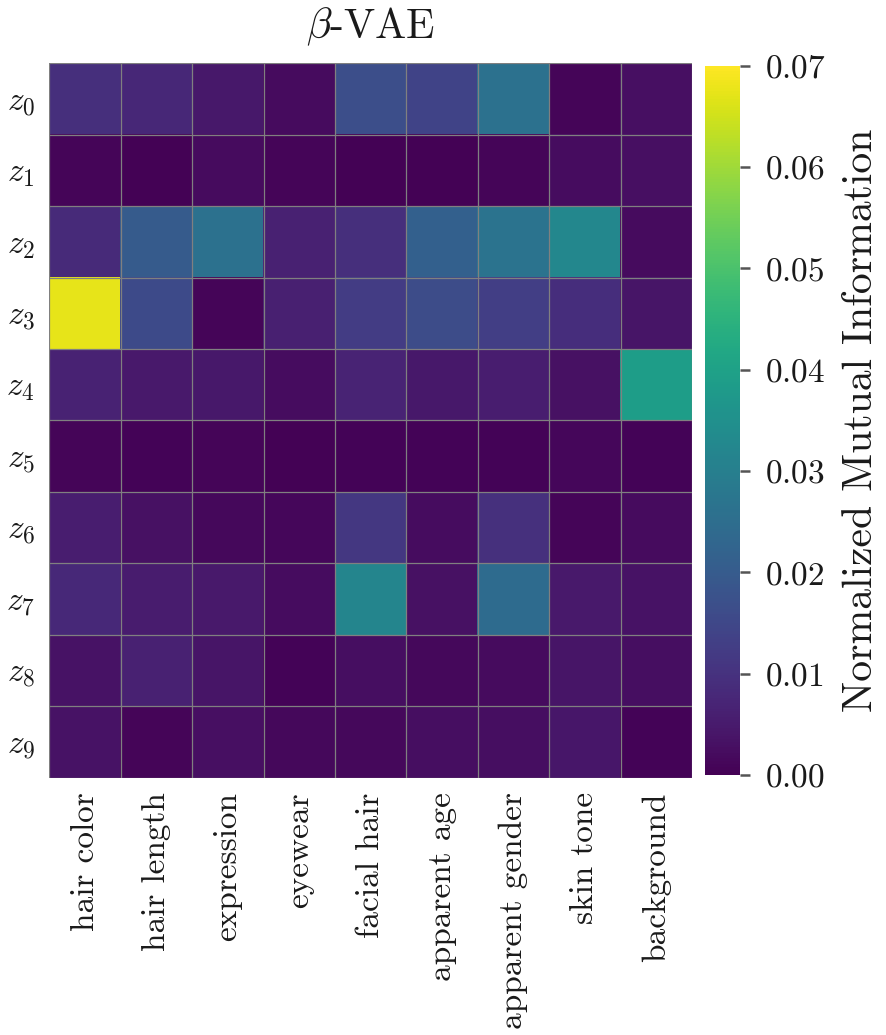}
        \caption{$\mathbf{M}^{\mathcal{F}}$}
        \label{fig:celeba_MF}
    \end{subfigure}
    \caption{Latent traversals (a) and matrix $\mathbf{M}^{\mathcal{F}}$ (b) on \textsc{CelebA} for the $\beta$-VAE, for the selected seed. In (a), each row varies a single latent dimension over $[-3, 3]$, while the others are fixed to zero, i.e., the mean of the prior. In (b), rows correspond to the latent dimensions and columns to the factors of Table~\ref{tab:vocab_celeba}, and each entry is obtained by pooling the entries of $\mathbf{M}$ over the concepts of the corresponding factor, as in Eq.~\eqref{eq:group}.}
    \label{fig:celeba_M}
\end{figure}

Figure~\ref{fig:celeba_M} reports the latent traversals and the factor-dependence matrix $\mathbf{M}^{\mathcal{F}}$ of the $\beta$-VAE on \textsc{CelebA}, for a single, randomly chosen seed.
In the absence of annotations, this matrix provides a concept-based interpretation of the learned latent space, associating each latent dimension with the vocabulary factors it depends on.
Since all dependences lie within a narrow range, up to $0.07$, we evaluate them in terms of their relative magnitude.
The strongest dependence in the whole matrix is exhibited by $z_3$, concentrated on \emph{hair color}, with weaker responses on other factors such as \emph{hair length} and \emph{apparent age}, consistently with the transition from dark to blonde hair in the traversals.
A similarly localized dependence is exhibited by $z_4$ on \emph{background}, with near-zero dependence on all the other factors, in line with the transition from a light to a dark background.
$z_7$ depends mainly on \emph{facial hair} and \emph{apparent gender}, two factors that are strongly correlated in facial images, as facial hair is predominantly present in male faces, matching the transition from female to male faces in the traversals.
$z_2$ exhibits a more diffuse dependence, spanning \emph{skin tone}, \emph{expression}, \emph{apparent gender}, \emph{apparent age}, and \emph{hair length}, the strongest being on \emph{skin tone}, which is the most visible change in its traversals.
The traversals also show that some dimensions encode characteristics not expressed by the vocabulary.
In particular, $z_0$ changes the hue of the background, which the vocabulary describes only in terms of brightness, and accordingly shows little dependence on \emph{background}.
Similarly, $z_6$ mainly changes the position and orientation of the head, which is not included in the vocabulary, and shows only weak dependences, mostly on \emph{facial hair} and \emph{apparent gender}.
This illustrates that the interpretation provided by CANDID is bounded by the concepts included in the vocabulary.
The remaining dimensions, namely $z_1$, $z_5$, $z_8$, and $z_9$, show weak or near-zero dependence on all factors, consistently with the small or imperceptible variations in their traversals.
Finally, \emph{eyewear} is not appreciably captured by any dimension.

\subsubsection{Concept-based description of latent representations.}
This subsection illustrates the concept-based description of individual observations, obtained through $\Omega$ as described in Section~\ref{sec:experimental_setup}, on observations of the test split of \textsc{CelebA} that are not used to compute the centroids.

\begin{figure}[h]
    \centering
    \includegraphics[width=0.9\linewidth]{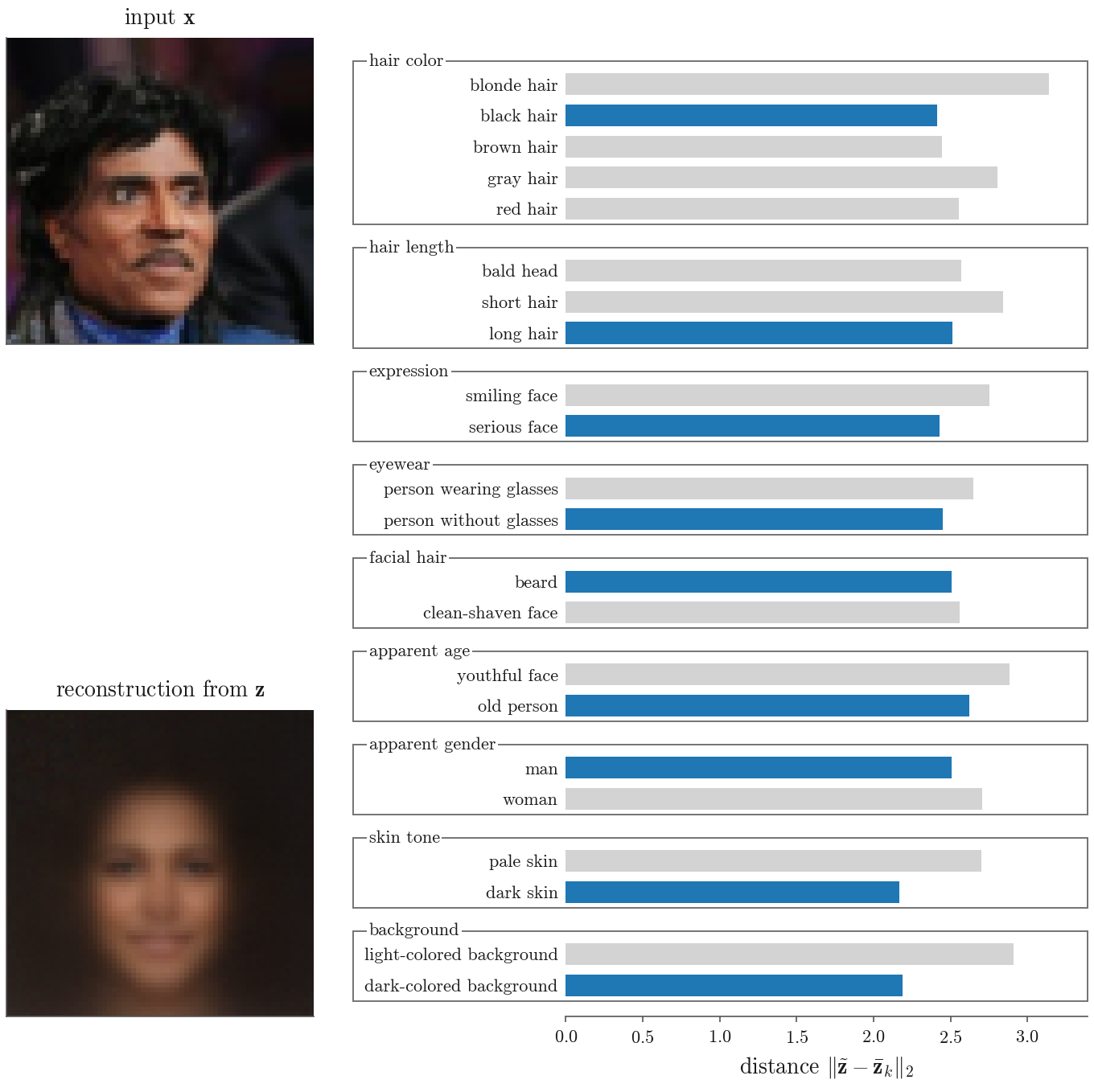}
    \caption{Concept-based description of the latent representation of an observation from \textsc{CelebA}, for the $\beta$-VAE of Figure~\ref{fig:celeba_traversals}.
    On the left, the input observation and its reconstruction from $\vect{z}$.
    On the right, for each factor, the Euclidean distance between $\tilde{\vect{z}}$ and the centroid of each concept, as in Eq.~\eqref{eq:nearest_centroid}, with the assigned concept, i.e., the one with the nearest centroid, highlighted in blue.
    }
    \label{fig:celeba_description}
\end{figure}

Figure~\ref{fig:celeba_description} shows the description obtained for an observation of \textsc{CelebA} with the $\beta$-VAE of Figure~\ref{fig:celeba_traversals}.
The latent representation of the observation is described by the concepts \emph{black hair}, \emph{long hair}, \emph{serious face}, \emph{person without glasses}, \emph{beard}, \emph{old person}, \emph{man}, \emph{dark skin}, and \emph{dark-colored background}.
The gap between the nearest and the second-nearest centroid indicates how distinctly each concept is assigned, ranging from a clear separation for \emph{background} and \emph{skin tone} to a narrow one for \emph{hair color}, \emph{hair length}, and \emph{facial hair}.

\begin{figure}[h]
    \centering
    \includegraphics[width=0.9\linewidth]{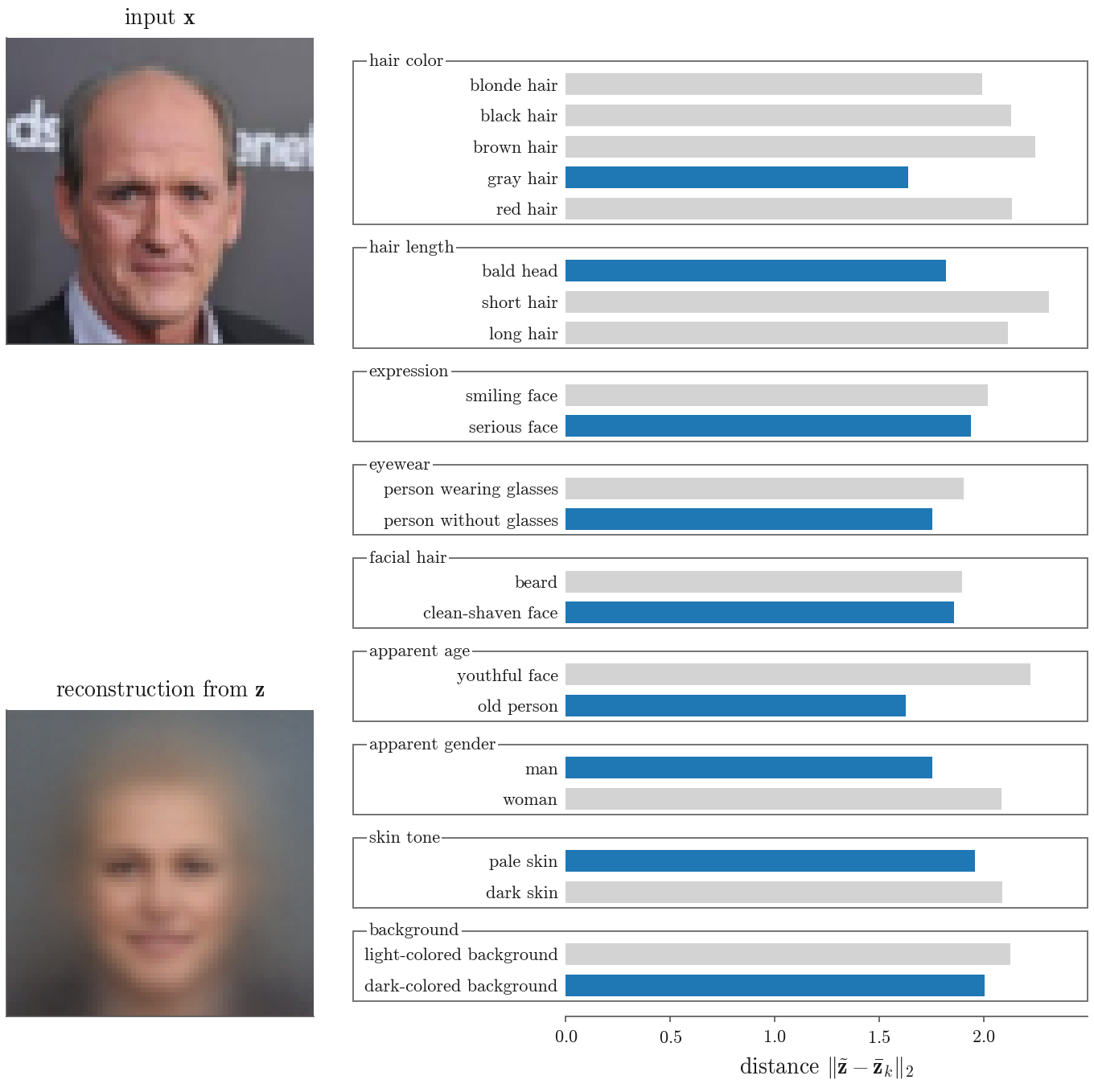}
    \caption{Concept-based description of the latent representation of a second observation from \textsc{CelebA}, obtained with the same $\beta$-VAE and organized as in Figure~\ref{fig:celeba_description}.}
    \label{fig:celeba_description_2}
\end{figure}

Figure~\ref{fig:celeba_description_2} shows the description obtained for a second observation with the same $\beta$-VAE.
In this case, the latent representation is described by the concepts \emph{gray hair}, \emph{bald head}, \emph{serious face}, \emph{person without glasses}, \emph{clean-shaven face}, \emph{old person}, \emph{man}, \emph{pale skin}, and \emph{dark-colored background}.
Compared to the first observation, the assigned concept changes for \emph{hair color}, \emph{hair length}, \emph{facial hair}, and \emph{skin tone}, consistently with the different characteristics of the two inputs, while it remains the same for the other factors, which the two inputs share.
As in the first example, the separation varies across factors, being clear for \emph{apparent age} and \emph{hair color} and narrow for \emph{expression} and \emph{facial hair}.
Overall, the two examples show that, using the same model and the same centroids, observations with different characteristics receive different descriptions that are consistent with their content.

\section{Discussion}
\label{sec:discussion}
In this section, we discuss the main properties and limitations of the proposed framework in light of the experimental results.

In CANDID, disentanglement is assessed with respect to the concept vocabulary, so that the same latent representation may be judged disentangled under one vocabulary and entangled under another. This is not specific to our approach. Indeed, label-based metrics are equally relative to the annotated factors, which reflect a choice made by whoever designed the dataset, and the factors of variation cannot be identified from the data alone without inductive biases or some form of supervision~\cite{locatello2019challenging}.
The framework makes this choice explicit and allows it to be adapted to the application at hand, so that disentanglement can be assessed with respect to the factors that are relevant in the domain under consideration, rather than to those that happen to be annotated. 
Conversely, characteristics not expressed by the vocabulary are neither evaluated nor interpreted, as observed on \textsc{CelebA}.

The scores computed through CANDID are generally lower than their label-based counterparts. This can be understood by regarding the concept characterizations as a relaxed form of the discrete labels used by label-based metrics.
While a label assigns exactly one value of each factor to every observation, natural language concepts are vague and partially overlapping, such as \emph{cyan} and \emph{cyan-green}, so that an observation may express none, one, or several concepts of the same factor. Moreover, the recognition of concepts depends on the formulation chosen for each of them, as semantically equivalent formulations may be mapped differently by $\psi_v$.
In the limit of mutually exclusive and exhaustive concepts recognized without error, each observation would express exactly one concept per factor, so that the concept characterizations would reduce to one-hot encodings of the discrete labels, i.e., the same information on which label-based metrics rely.
Lower absolute scores are thus expected, and the scores are meant to compare models evaluated on the same dataset with the same vocabulary, rather than to be read in absolute terms.

The matrices $\mathbf{M}$ and $\mathbf{M}^{\mathcal{F}}$ provide different levels of detail, and both can be useful. $\mathbf{M}^{\mathcal{F}}$ summarizes the dependence at the level of factors and yields a more consistent agreement with label-based metrics across all benchmarks, as pooling removes the penalty on dimensions whose dependence is spread over the concepts of a single factor. $\mathbf{M}$ instead retains the dependence on individual concepts, revealing which values of a factor are captured by each latent dimension, and remains applicable when no partition of the vocabulary into factors is available, while still yielding positive correlations with label-based metrics.

Beyond the evaluation of disentanglement, both $\mathbf{M}$ and $\mathbf{M}^{\mathcal{F}}$ allow interpreting the latent dimensions, by associating each of them with the concepts or factors of the vocabulary it depends on, as shown on \textsc{3DShapes} and, in the absence of annotations, on \textsc{CelebA}.
The framework also provides concept-based descriptions of individual observations, through the concepts their latent representations express, as illustrated on \textsc{CelebA}. Such descriptions reflect what the model represents of an observation rather than what the observation contains.

CANDID observes the latent representations only through the concept characterizations, so that its assessment is bounded by the capabilities of the functions realizing $\psi_x$, $\psi_v$, and $\Phi$.
For instance, CLIP is known to favor foreground objects over background elements~\cite{chew2026clip,li2025unbiased}, and in our experiments on \textsc{3DShapes} the dependences on floor and wall hue are indeed weaker than those on the shape and hue of the object.

Finally, like most disentanglement metrics, CANDID relies on the statistical dependence between latent dimensions and concepts, and does not take into account possible causal relations among the factors of variation~\cite{scholkopf2021toward,yang2021causalvae}, so that a latent dimension depending on several factors may reflect such relations rather than an entangled representation.
\section{Conclusions}
\label{sec:conclusions}

In this work, we proposed CANDID, a framework to evaluate and interpret the disentanglement of latent representations without instance-level annotations, relying only on a concept vocabulary specified once at the dataset level.
CANDID maps observations and concepts into a common space, characterizes each observation in terms of the concepts it expresses, and measures the dependence between latent dimensions and concepts, from which established disentanglement metrics, namely DCI-D, DCI-C, and MIG, are computed at the level of both concepts and factors.
We instantiated it for images through CLIP, SpLiCE, and the normalized MI, and evaluated an AE, a VAE, and AdaGVAE on \textsc{3DShapes}, \textsc{dSprites}, and \textsc{MPI3D-Real}.
On these benchmarks, the resulting scores correlated positively with those of label-based metrics, and those computed at the level of factors preserved the ordering of models they established for all metrics.
On \textsc{CelebA}, without using its annotations, CANDID yielded scores largely consistent with the expected ordering among models, together with a concept-based interpretation of the latent dimensions and of individual observations.

Several directions remain open for future work. 
First, as discussed in Section~\ref{sec:discussion}, the vocabulary introduces an intrinsic component of noise, due to the vagueness and overlap of natural language concepts and to the dependence of their recognition on the chosen formulation. A systematic study of the sensitivity of the scores to the composition and wording of the vocabulary, e.g., by replacing concepts with synonyms or varying the granularity of continuous factors, would quantify this noise and could guide the design of less noisy vocabularies. A similar study should address the sparsity level of the concept characterizations, which determines the concepts considered expressed in each observation.

Second, the framework requires a dependence measure $\delta$, which we realized through the MI estimated on discretized variables, with the latent dimensions discretized into 20 bins following common practice~\cite{locatello2019challenging}. Other discretizations, other estimators of the MI, as well as other dependence measures, could improve the assessment, and their comparison is left to future work.

Third, the components of CANDID could be realized through other models, e.g., other vision-language models~\cite{jia2021scaling,zhai2023sigmoid,tschannen2025siglip}, whose effect on the scores remains to be assessed, or models for other modalities, such as audio-language models~\cite{elizalde2023clap}, extending the framework beyond images, as allowed by its domain-agnostic formulation.

Finally, since the concept characterizations act as automatically obtained instance-level weak labels, they could be used to encourage disentanglement during training, in the spirit of weakly supervised approaches~\cite{locatello2020weakly}. In this case, training and evaluating with the same vocabulary would make the evaluation circular, and the biases of the vision-language model could be transferred to the learned representations.

\section*{Acknowledgements}
\label{sec:Acknowledgements}
This work was funded by the PNRR MUR project PE0000013-FAIR (CUP: E63C25000630006).

\bibliographystyle{unsrt}
\bibliography{bibliography}

\newpage

\appendix
\section{Background}
\label{appendix_sec:background}
This appendix provides background on VAE, CLIP, and SpLiCE, as well as on the label-based disentanglement metrics adapted by the proposed framework.

\subsection{Variational autoencoders}
\label{appendix_subsec:vae}
Let $\mathcal{D}=\{\vect{x}^{(i)}\}_{i=1}^{N}$ be a dataset of $N$ observations $\vect{x}^{(i)} \in \mathbb{R}^{d_x}$ drawn from an unknown data-generating process.
A variational autoencoder (VAE)~\cite{kingma2013auto} is a deep latent variable model that assumes each observation is generated from a low-dimensional latent variable $\vect{z} \in \mathbb{R}^{d_z}$, with $d_z \ll d_x$, through a learned generative model $p(\vect{x}|\vect{z};\theta)$ parameterized by a neural network decoder.
Since the true posterior is intractable, inference is approximated by a model $q(\vect{z}|\vect{x};\phi)$, defined as follows:
\begin{equation}
    q(\vect{z}|\vect{x};\phi) = 
    \mathcal{N}\!\left(\vect{z};\vect{\mu}(\vect{x};\phi), 
    \mathrm{diag}(\vect{\sigma}^2(\vect{x};\phi))\right),
    \label{eq:vae_posterior}
\end{equation}
whose parameters $\vect{\mu}(\vect{x};\phi)$ and $\vect{\sigma}^2(\vect{x};\phi)$ are produced by a neural network encoder as a function of the input observation $\vect{x}$. The encoder and decoder networks are jointly trained by maximizing the evidence lower bound (ELBO):
\begin{equation}
    \mathrm{ELBO}(\phi,\theta,\vect{x})
    =
    \mathbb{E}_{q(\vect{z}|\vect{x};\phi)}
    \big[
    \log p(\vect{x}|\vect{z};\theta)
    \big]
    -
    D_\mathrm{KL}\!\left(
    q(\vect{z}|\vect{x};\phi)
    \,\|\,
    p(\vect{z})
    \right),
    \label{eq:vae_elbo}
\end{equation}
where $p(\vect{z}) = \mathcal{N}(\vect{0}, I)$ is a standard isotropic Gaussian prior, the first term encourages faithful reconstruction of the input, and the second regularizes the approximate posterior toward the prior. Gradients are propagated through the stochastic sampling step via the reparameterization trick~\cite{kingma2013auto}, which expresses latent samples as deterministic transformations of auxiliary noise variables, enabling end-to-end differentiable training. 
Since $p(\vect{z})$ has diagonal covariance, it factorizes as a product of independent per-dimension Gaussians; this factorized form encourages the approximate posterior to be factorized as well, providing the basic mechanism through which VAEs promote independence among latent dimensions; this pressure is made explicit in $\beta$-VAE~\cite{higgins2017betavae}, which strengthens it by upweighting the KL term in the ELBO.

\subsection{Contrastive language-image pre-training}
\label{appendix_subsec:clip}
Contrastive language-image pre-training (CLIP)~\cite{radford2021learning} is a vision-language model that learns a shared $d_e$-dimensional embedding space for images and text by training on large-scale image-text pairs via a contrastive objective.
CLIP comprises an image encoder $f$ and a text encoder $g$, both mapping their respective inputs to a common embedding space $\mathbb{R}^{d_e}$, and is trained to align the embeddings of matching image-text pairs while separating those of non-matching ones.
The resulting embedding space exhibits rich semantic structure: images and texts with similar semantic content are mapped to nearby regions, enabling zero-shot recognition and cross-modal retrieval.
Of particular relevance to the present work is the fact that individual natural language concepts $v$ can be encoded via $g$ as $\vect{e}^{\text{text}} = g(v) \in \mathbb{R}^{d_e}$, producing concept vectors that reside in the same space as image embeddings $\vect{e}^{\text{img}} = f(\vect{x}) \in \mathbb{R}^{d_e}$, making CLIP a natural bridge between image data and human-meaningful concept vocabularies.

\subsection{Sparse linear concept embeddings}
\label{appendix_subsec:splice}
The sparse linear concept embeddings (SpLiCE)~\cite{bhalla2024interpreting} method decomposes CLIP image embeddings into sparse, non-negative linear combinations of the CLIP text embeddings of concepts from a given natural language vocabulary, thereby exposing their concept-level structure.
To reduce the gap between the image and text modalities, each embedding is normalized to unit norm, mean-centered by subtracting the mean embedding of its modality, and normalized again.
Given a vocabulary $\mathcal{V} = \{v_1, \dots, v_t\}$ of $t$ concepts, SpLiCE constructs a concept dictionary $\mathbf{V} \in \mathbb{R}^{d_e \times t}$ whose columns are the processed CLIP text embeddings of the vocabulary concepts, i.e., $\mathbf{V} = [g(v_1) \mid \cdots \mid g(v_t)]$, where $g$ denotes the CLIP text encoder.
For a given input image $\vect{x}$ with processed CLIP embedding $\vect{e}^{\text{img}} = f(\vect{x})$, SpLiCE solves the sparse recovery problem
\begin{equation}
\vect{w}^* = \operatorname*{argmin}_{\vect{w} \geq \vect{0}}
\left\| \vect{e}^{\text{img}} - \mathbf{V}\vect{w} \right\|_2^2 + 2\lambda \|\vect{w}\|_1,
\label{eq:splice}
\end{equation}
where $\lambda > 0$ controls the sparsity of the solution.
The resulting coefficient vector $\vect{w}^* \in \mathbb{R}^t_+$ is sparse and non-negative, with each non-zero entry $w^*_k$ quantifying the contribution of the corresponding concept $v_k$ to the embedding of the input image $\vect{x}$.

\subsection{Disentanglement metrics}
\label{appendix_subsec:disent_metrics}
Let $\vect{z} \in \mathbb{R}^{d_z}$ denote the latent representation of an input observation $\vect{x}$, and $y_1, \dots, y_K$ the labels of its $K$ factors of variation.
Among the most widely adopted evaluation protocols, the framework proposed in~\cite{eastwood2018framework}, named disentanglement, completeness and informativeness (DCI), trains $K$ regressors to predict each factor $y_k$ from $\vect{z}$, yielding a matrix of relative importances $\mathbf{R} \in \mathbb{R}_{\geq 0}^{d_z \times K}$, where $R_{jk}$ denotes the relative importance of $z_j$ for predicting $y_k$. 
From $\mathbf{R}$, three complementary criteria are defined. Let $\mathbf{P}$ and $\tilde{\mathbf{P}}$ denote the row- and column-normalized versions of $\mathbf{R}$, with $P_{jk} = R_{jk} / \sum_{k'} R_{jk'}$ and $\tilde{P}_{jk} = R_{jk} / \sum_{j'} R_{j'k}$, respectively. The disentanglement $D_j$ quantifies the degree to which $z_j$ captures at most one factor of variation,
\begin{equation}
    D_j = 1 - H_K(\mathbf{P}_{j, \cdot}),
    \label{eq:dci_d}
\end{equation}
where $H_K(\cdot)$ denotes the entropy computed with logarithm base $K$, so that $D_j \in [0,1]$. The overall disentanglement score is then obtained as the weighted average $D = \sum_j \rho_j D_j$, where $\rho_j = \sum_k R_{jk} / \sum_{j',k'} R_{j'k'}$ down-weights irrelevant dimensions.
The completeness $C_k$ quantifies the degree to which the $k$-th factor of variation is captured by a single latent dimension,
\begin{equation}
    C_k = 1 - H_{d_z}(\tilde{\mathbf{P}}_{\cdot, k}),
    \label{eq:dci_c}
\end{equation}
where $H_{d_z}(\cdot)$ denotes the entropy computed with logarithm base $d_z$, so that $C_k \in [0,1]$. 
Following the implementation of~\cite{locatello2019challenging}, the overall completeness score is then obtained as the weighted average $C = \sum_k \tilde{\rho}_k C_k$, where $\tilde{\rho}_k = \sum_j R_{jk} / \sum_{j',k'} R_{j'k'}$ weights each factor by its total importance, analogously to $\rho_j$.
In practice, the authors employ both linear and non-linear regressors, as the regressor capacity affects the resulting scores. 
We focus on disentanglement and completeness, as these are the criteria we later adapt, whereas informativeness, which measures the prediction error of the regressors, is not used in this work.

While DCI relies on the predictive capacity of a regressor, a second family of metrics grounds disentanglement directly in MI. Among these, the mutual information gap (MIG)~\cite{chen2018isolating} measures, for each factor $y_k$, the normalized gap between the MI of the two latent dimensions most informative about it,
\begin{equation}
    \mathrm{MIG}(y_k) = \frac{1}{H(y_k)}\bigl(I(z_{j^*}; y_k) - I(z_{j^\circ}; y_k)\bigr),
    \label{eq:mig}
\end{equation}
where $z_{j^*}$ and $z_{j^\circ}$ are the latent dimensions yielding the highest and second-highest MI with $y_k$, $I(\cdot\,;\cdot)$ denotes the MI, and the entropy $H(y_k)$ normalizes the gap to $[0,1]$. A large value indicates that the factor is captured predominantly by a single latent dimension. The overall MIG score is obtained by averaging over all factors, i.e., $\mathrm{MIG} = \frac{1}{K}\sum_k \mathrm{MIG}(y_k)$.

\section{Concept Vocabularies}
\label{app:vocabularies}

This section reports the concept vocabularies used for \textsc{dSprites}, \textsc{MPI3D-Real}, and \textsc{CelebA}, while the one for \textsc{3DShapes} is reported in the main text as an illustrative example (Table~\ref{tab:vocab_3dshapes}). 
For \textsc{dSprites} and \textsc{MPI3D-Real}, the vocabularies are derived from the annotated factors of variation following the rationale described in Section~\ref{sec:experimental_setup}. 
For \textsc{CelebA}, whose annotations are not used, the vocabulary is instead specified according to the characteristics expected to be present in facial images, with its concepts organized into factors a priori.

\begin{table}[h!]
\centering
\caption{Concept vocabulary for \textsc{dSprites}.}
\label{tab:vocab_dsprites}
\scalebox{0.9}{
    \begin{tabular}{ll}
    \toprule
    \textbf{Factor} & \textbf{Concept} \\
    \midrule
    shape        & square, ellipse, heart \\
    scale        & small object, medium-sized object, large object \\
    orientation  & object aligned with the image axes, object tilted by 45 degrees, \\
                 & horizontally elongated object, vertically elongated object \\
    $x$-position & object on the left, object on the right \\
    $y$-position & object at the top, object at the bottom \\
    \bottomrule
    \end{tabular}
}
\end{table}

\begin{table}[h!]
\centering
\caption{Concept vocabulary for \textsc{MPI3D-Real}.}
\label{tab:vocab_mpi3dreal}
\scalebox{0.9}{
    \begin{tabular}{ll}
    \toprule
    \textbf{Factor} & \textbf{Concept} \\
    \midrule
    object color     & white object, green object, red object, blue object, \\
                     & brown object, olive object \\
    object shape     & cone, cube, cylinder, hexagonal prism, pyramid, sphere \\
    object size      & small object, large object \\
    camera height    & photo taken from above, photo taken from the side, photo taken from below \\
    background color & purple ring, teal ring, pink ring \\
    horizontal axis  & object close to the camera, large object in the foreground, \\
                     & object in the lower part of the image, object raised high above the pole, \\
                     & object at the top of the image, object far from the camera, \\
                     & small distant object, object behind the pole, \\
                     & object in front of the pole \\
    vertical axis    & object on the left side of the image, object to the left of the pole, \\
                     &  object in the center of the image, object on the right side of the image, \\
                     & object to the right of the pole \\
    \bottomrule
    \end{tabular}
}
\end{table}

\begin{table}[h!]
\centering
\caption{Concept vocabulary for \textsc{CelebA}.}
\label{tab:vocab_celeba}
\scalebox{0.9}{
    \begin{tabular}{ll}
    \toprule
    \textbf{Factor} & \textbf{Concept} \\
    \midrule
    hair color      & blonde hair, black hair, brown hair, gray hair, red hair \\
    hair length     & bald head, short hair, long hair \\
    expression      & smiling face, serious face \\
    eyewear         & person wearing glasses, person without glasses \\
    facial hair     & beard, clean-shaven face \\
    apparent age    & youthful face, old person \\
    apparent gender & man, woman \\
    skin tone       & pale skin, dark skin \\
    background      & light-colored background, dark-colored background \\
    \bottomrule
    \end{tabular}
}
\end{table}

\end{document}